\documentclass[11pt,a4paper]{article}
\usepackage[margin=1in]{geometry}
\usepackage[T1]{fontenc}
\usepackage{amsmath,amssymb,amsthm}
\usepackage{mathptmx}
\usepackage{microtype}
\usepackage[round,authoryear]{natbib}
\usepackage{xcolor}
\usepackage[hidelinks]{hyperref}
\newtheorem{theorem}{Theorem}
\newtheorem{proposition}[theorem]{Proposition}
\newtheorem{corollary}[theorem]{Corollary}
\newenvironment{keywords}{\par\smallskip\noindent\textit{Keywords: }\ignorespaces}{\par\medskip}
\newcommand{\E}{\mathbb E}
\newcommand{\Pstar}{\mathbb P_*}
\newcommand{\Hk}{\mathcal H_*}
\newcommand{\X}{\mathcal X}
\newcommand{\KL}{\operatorname{KL}}
\newcommand{\tr}{\operatorname{Tr}}
\newcommand{\norm}[1]{\left\|#1\right\|}
\newcommand{\ip}[2]{\left\langle#1,#2\right\rangle}
\newcommand{\thh}{\widehat\theta}
\theoremstyle{remark}
\newtheorem{insightremark}{Remark}
\theoremstyle{plain}
\title{Convergence Rates of GP-UCB with Estimated Covariance Parameters}
\author{Wang Haowei\\ National University of Singapore}
\date{}
\begin{document}
\maketitle
\begin{abstract}
Bayesian optimization (BO) commonly estimates Gaussian process covariance parameters by maximum likelihood in practice, whereas standard regret analyses assume known parameters. In the Bayesian setting, we study how sequential maximum likelihood estimation (MLE) of the marginal variance and length scale of a Mat\'ern kernel affects the convergence of GP-UCB. We first show that estimating covariance parameters does not prevent no-regret convergence for any smoothness $\nu>0$ and finite dimension. However, the convergence rate depends not only on predictive accuracy at evaluated locations but also on the extent to which the maximum acquisition value underestimates the true optimum. To understand how covariance parameter estimation affects this rate, we show that estimation errors in the marginal variance and length scale can compensate for each other. Furthermore, we find that reducing posterior uncertainty about the objective does not necessarily provide proportional information about its covariance. Consequently, the accuracy required of covariance parameter estimation depends on how the objective is learned during optimization. Building on these findings, we identify sufficient conditions under which covariance parameter estimation does not preclude an almost-sure regret rate of $O(\sqrt T\log^2 T)$ for sequential-MLE GP-UCB.
\end{abstract}

\section{Introduction}
Bayesian optimization (BO) seeks to optimize an unknown function from sequential evaluations. A widely studied algorithm is Gaussian process upper confidence bound (GP-UCB), which selects each evaluation point by maximizing the sum of a posterior mean and a multiple of a posterior standard deviation \citep{srinivas2010}. In the Bayesian setting with known covariance parameters, GP-UCB attains regret bounds of order $\sqrt{T\gamma_T}$ up to logarithmic factors, where $\gamma_T$ is the maximum information gain. In practice, however, the covariance parameters are commonly estimated by maximizing the marginal likelihood of the observations collected so far. Since these parameters determine both the posterior mean and variance, their estimation affects the acquisition function and hence the subsequent sampling decisions. It is therefore important to understand whether the convergence guarantees established under known covariance parameters remain valid when these parameters are estimated, and how their estimation affects the convergence rate of BO.

In this paper, we investigate these questions in the Bayesian setting, where the objective is drawn from a Mat\'ern GP with unknown but fixed marginal variance and length scale, known smoothness, and known positive Gaussian noise variance. We focus on the conventional GP-UCB algorithm that uses covariance parameters estimated by sequential maximum likelihood estimation (MLE).

The main technical difficulty is that the fitted posterior generally differs from the true conditional distribution of the objective given the observations. Consequently, the confidence bounds underlying classical GP-UCB analyses cannot be directly applied to the fitted posterior. A natural approach is to first establish convergence of the estimated covariance parameters to their true values and then quantify the discrepancy between the fitted and true posteriors. However, for Mat\'ern kernels in low dimensions it may be impossible to recover the true marginal variance and length scale individually, even as the number of observations tends to infinity within a fixed domain \citep{zhang2004}. Moreover, even if the parameter estimates converge to their true values, the resulting posterior mean discrepancy may not decrease sufficiently fast relative to the shrinking posterior standard deviation. The problem is further complicated by the sequential nature of BO: the estimated parameters affect where BO samples next, while the locations sampled determine what information is acquired about these parameters. These difficulties motivate an alternative approach in which we investigate the predictive and exploratory properties required for optimization convergence, instead of first establishing convergence of the estimated covariance parameters. In this paper, we show that these predictive and exploratory properties do lead to a cumulative regret bound. In particular, we relate cumulative regret to the accumulated underestimation of the optimum by the maximum acquisition value. Sequential predictive accuracy controls the remaining prediction errors, while exploration ensures that the acquisition underestimation vanishes. Together, these properties establish no-regret convergence and provide the basis for our subsequent analysis of the regret rate.


Our main contributions are as follows.
\begin{itemize}
\item We establish almost-sure and Bayesian expected no regret for GP-UCB with sequential MLE and logarithmic exploration, for any Mat\'ern smoothness $\nu>0$ and finite dimension (Theorem~\ref{thm:regret}). The key statistical challenge is that MLE fits past observations, whereas BO predicts each new observation using updated parameter estimates. By exploiting the analytic dependence of GP predictions on covariance parameters, we establish an $O(\log^4 T)$ bound on cumulative predictive KL divergence under arbitrary predictable sampling (Theorem~\ref{thm:prediction}). We then show that GP-UCB reduces posterior uncertainty uniformly over the domain and that any underestimation of the true optimum by the maximum acquisition value vanishes asymptotically. Together, these results establish no-regret convergence without requiring the estimated covariance parameters to converge to their true values. In short, estimating covariance parameters does not prevent convergence.
\item Although sequential MLE controls predictive discrepancies at evaluated locations, the convergence rate also depends on whether the acquisition function remains sufficiently optimistic about the true optimum. For $\nu>2$, we show that achieving an almost-sure regret rate of $O(\sqrt T\log^2 T)$ is equivalent to controlling the accumulated amount by which the maximum acquisition value falls below the true optimum at the same rate (Theorem~\ref{thm:localized}). This result is obtained by localizing information gain to near-optimal regions, and it identifies the additional quantity that must be controlled to establish fast regret convergence. Accurate predictions alone do not ensure fast convergence.
\item To understand how covariance parameter estimation affects the convergence rate, we first examine how estimation errors affect posterior predictions. For $d\leq3$, we show that errors in estimating the marginal variance $a$ and length scale $\ell$ can compensate for each other: their effects on posterior predictions become asymptotically negligible relative to posterior uncertainty when their estimation errors preserve the true value of $a\ell^{-2\nu}$ and posterior uncertainty vanishes uniformly(Theorem~\ref{thm:directions}). We further show that reducing uncertainty about the objective throughout the domain need not provide proportional information about its covariance parameters (Theorem~\ref{thm:feedback} and the counterexample in the appendix). By exploiting the optimality of MLE, we establish that even when the estimate of $a\ell^{-2\nu}$ converges to its true value, persistent underestimation of the optimum by the maximum acquisition value requires information about covariance scale to grow disproportionately slowly relative to information acquired about the objective (Theorem~\ref{thm:mleoptimism}). These results explain why the accuracy required of covariance parameter estimation depends on how the objective is learned during optimization, and show that learning the objective and learning its covariance are different tasks.
\end{itemize}

Combining these findings, we identify conditions under which covariance parameter estimation need not limit the convergence rate of BO. In particular, for $\nu>2$ and $d\leq3$, sufficient information about covariance scale relative to the progress in learning the objective ensures that sequential-MLE GP-UCB achieves almost-sure $O(\sqrt T\log^2 T)$ regret with sufficiently large logarithmic exploration. Our findings also provide a theoretical basis for understanding when inaccurate covariance parameter estimates warrant concern and why improving the statistical fit of the GP need not improve optimization performance. We discuss these implications for the application of BO in Section~\ref{sec:practice}.

\subsection{Related work}
The convergence of GP-based BO has been extensively studied in both the Bayesian and frequentist settings \citep{srinivas2010,chowdhury2017,vakili2021}. Recent work has further improved the cumulative regret bounds of GP-UCB to near-square-root rates for sufficiently smooth kernels in the Bayesian setting \citep{iwazaki2025}. These analyses assume known covariance parameters.

Several studies have considered BO with unknown covariance parameters. \citet{bull2011} show that EI with standard parameter estimation methods may fail to converge in the noiseless setting, while \citet{wangdefreitas2014} establish cumulative regret bounds for EI under restrictions on covariance parameter estimates. For GP-UCB, \citet{berkenkamp2019,ziomek2024} develop methods that progressively expand the function class and balance different length scales, respectively. \citet{ha2024} introduce additional random evaluations and a modified parameter estimation method to obtain convergence guarantees. Other approaches include selecting among candidate GP priors \citep{lu2023,ziomek2025,sandberg2025} and learning GP priors from related optimization tasks \citep{wang2018,wang2024}. While these studies provide important approaches to BO with unknown covariance parameters, the convergence properties of conventional GP-UCB with sequential MLE remain less understood.

Our work is also related to studies on Mat\'ern covariance parameter estimation \citep{zhang2004,kaufman2013,tang2021} and GP prediction with estimated or misspecified covariance parameters \citep{kirchner2022,teckentrup2020}. However, in BO covariance parameter estimation affects not only posterior predictions but also subsequent sampling decisions. Our analysis draws on sequential maximum likelihood and likelihood-ratio methods\citep{kotlowski2011,emmenegger2023,neiswanger2021} to investigate this interaction and understand how covariance parameter estimation affects the convergence of conventional GP-UCB.

\section{Problem setup}\label{sec:setting}
\subsection{Gaussian process model}
We seek to maximize an unknown function $f$ over $\X=[0,1]^d$ for fixed $d\geq1$. In the Bayesian setting we assume $f\sim\mathrm{GP}(0,k_{\theta_*})$. Write $\theta=(a,\ell)$ and define the Mat\'ern kernel $k_\theta$ by
\[
 k_\theta(x,x')=\frac{a}{2^{\nu-1}\Gamma(\nu)}
 \left(\frac{\sqrt{2\nu}r}{\ell}\right)^\nu
 B_\nu\!\left(\frac{\sqrt{2\nu}r}{\ell}\right).
\]
Here $r=\norm{x-x'}_2$. The marginal variance is $a>0$ and the isotropic length scale is $\ell>0$. The smoothness parameter is $\nu>0$. Here $B_\nu$ is the modified Bessel function of the second kind. At $r=0$ we set $k_\theta(x,x)=a$ by continuity. We use a continuous version of the GP. The smoothness $\nu$ is known whereas the true covariance parameters $\theta_*=(a_*,\ell_*)$ are unknown but fixed. We assume $\theta_*\in\Theta=[a_-,a_+]\times[\ell_-,\ell_+]$, where $0<a_-\leq a_+<\infty$ and $0<\ell_-\leq\ell_+<\infty$ are known.

At round $t$ we select $x_t\in\X$ and observe $y_t=f(x_t)+\varepsilon_t$. The noise $\varepsilon_t\stackrel{\mathrm{iid}}{\sim}N(0,\lambda)$ is independent of $f$ and has known variance $\lambda>0$. Let $X_t=(x_1,\ldots,x_t)$ and $Y_t=(y_1,\ldots,y_t)^\top$. Let $U$ denote the algorithmic randomization drawn at time zero independently of $f$ and the noise. The available information is $\mathcal F_t=\sigma(U,X_t,Y_t)$ with $\mathcal F_0=\sigma(U)$. We require $x_t$ to be $\mathcal F_{t-1}$-measurable (a predictable sampling rule). 

For each $\theta\in\Theta$ we write $\mathbb P_\theta$ and $\mathbb E_\theta$ for probability and expectation under the GP with covariance parameters $\theta$. These account for the observation noise and algorithmic randomization. We use the same sampling rule (as a function of the available information) and the same distribution of $U$ under all candidate models. We work under the true model $\Pstar=\mathbb P_{\theta_*}$ with expectation $\E_*=\mathbb E_{\theta_*}$. 

\subsection{Sequential maximum likelihood estimation and GP-UCB}
Under $\mathbb P_\theta$, the posterior distribution of $f(x)$ given $\mathcal F_t$ is Gaussian with mean and variance \citep{rasmussen2006,srinivas2010}
\begin{align}
 \mu_{\theta,t}(x)&=k_{\theta,t}(x)^\top A_{\theta,t}^{-1}Y_t,\notag\\
 \sigma_{\theta,t}^2(x)&=k_\theta(x,x)-k_{\theta,t}(x)^\top A_{\theta,t}^{-1}k_{\theta,t}(x),
 \label{eq:posterior}
\end{align}
where $k_{\theta,t}(x)=(k_\theta(x_1,x),\ldots,k_\theta(x_t,x))^\top$, $K_{\theta,t}=[k_\theta(x_i,x_j)]_{i,j=1}^t$ and $A_{\theta,t}=K_{\theta,t}+\lambda I$. Initially $\mu_{\theta,0}(x)=0$ and $\sigma_{\theta,0}^2(x)=a$. The predictive variance of a noisy observation at $x$ is $\lambda+\sigma_{\theta,t}^2(x)$.

After $t$ evaluations, we estimate the covariance parameters by maximum likelihood, i.e., $\thh_t\in\arg\max_{\theta\in\Theta}\mathcal L_t(\theta)$, where
\begin{equation}\label{eq:likelihood}
 \mathcal L_t(\theta)=-\frac12Y_t^\top A_{\theta,t}^{-1}Y_t
 -\frac12\log\det A_{\theta,t}-\frac t2\log(2\pi).
\end{equation}
We set $\mathcal L_0=0$ and take any $\mathcal F_0$-measurable $\thh_0\in\Theta$. By continuity and compactness, a maximizer exists; we assume a measurable choice of an exact global maximizer at every round.

Under predictable sampling we obtain \eqref{eq:posterior} by sequential Gaussian conditioning. The likelihood $\exp\{\mathcal L_t(\theta)\}$ is the product of the one-step predictive densities (Appendix~\ref{app:operators}). 

The subscript $*$ denotes quantities evaluated at $\theta_*$. In particular, $\mu_{*,t}=\mu_{\theta_*,t}$ and $\sigma_{*,t}=\sigma_{\theta_*,t}$. The fitted GP uses $\widehat\mu_t=\mu_{\thh_t,t}$ and $\widehat\sigma_t=\sigma_{\thh_t,t}$. The true posterior (also called the oracle posterior) uses the true covariance parameters and the same observations as the fitted GP. 

Following \citet{srinivas2010}, GP-UCB with sequential MLE selects a measurable maximizer
\begin{equation}\label{eq:ucb}
 x_t\in\arg\max_{x\in\X}a_t(x),\qquad
 a_t(x)=\widehat\mu_{t-1}(x)+\sqrt{\beta_t}\,\widehat\sigma_{t-1}(x).
\end{equation}
where $\beta_t=C_\beta\log(e+t)$ for a fixed $C_\beta>0$. The acquisition using the true parameters and the same history is $a_t^*(x)=\mu_{*,t-1}(x)+\sqrt{\beta_t}\,\sigma_{*,t-1}(x)$. 

\subsection{Regret and information gain}
Let $x^*\in\arg\max_{x\in\X}f(x)$ and $f^*=f(x^*)$. The instantaneous regret is $r_t=f^*-f(x_t)$ and the cumulative regret after $T$ rounds is $R_T=\sum_{t=1}^T r_t$. Write $\mathrm{BR}_T=\E_* R_T$ for Bayesian expected regret. An algorithm achieves almost-sure no regret if $R_T/T\to0$ almost surely and Bayesian expected no regret if $\mathrm{BR}_T/T\to0$.

As in \citet{srinivas2010}, define the maximum information gain of the true GP after $T$ evaluations by
\[
 \gamma_T=\sup_{X_T\in\X^T}\frac12\log\det(I+\lambda^{-1}K_{*,T}).
\]
The supremum includes repeated locations. By the standard posterior variance identity \citep[Lemmas~5.3--5.4]{srinivas2010}, $\sum_{t=1}^T\sigma_{*,t-1}^2(x_t)\leq C\gamma_T$. Here we apply the log-determinant identity to each realized sequence of locations. For the Mat\'ern kernel, $\gamma_T=\widetilde O(T^{d/(2\nu+d)})$ for every $\nu>0$ (see \citet{vakili2021} and the direct bound in Appendix~\ref{app:localized}). Here $\widetilde O$ suppresses logarithmic factors.

Two quantities are useful for analyzing GP-UCB with estimated covariance parameters. First, the acquisition may underestimate the true optimum. Define
\begin{equation}\label{eq:deficit}
 o_t=[f^*-\max_{x\in\X}a_t(x)]_+,\qquad \mathcal O_T=\sum_{t=1}^T o_t,
\end{equation}
where $[z]_+=\max(z,0)$. Thus $o_t$ is the amount by which the maximum acquisition value falls below $f^*$. We call the acquisition optimistic if $o_t=0$. Asymptotic optimism means $o_t\to0$ and eventual optimism means $o_t=0$ for all sufficiently large $t$. Of note, this requires the acquisition maximum to be at least $f^*$ but does not require $a_t(x)\geq f(x)$ for every $x$. 

Second, we study uniform reduction of posterior uncertainty: $\sup_{x\in\X}\sigma_{*,t}(x)\to0$. Uniform bounds on the ratios of Mat\'ern spectral densities give constants $m_0,M_0>0$ such that the following holds for every history:
\begin{equation}\label{eq:varcomp}
 m_0\sigma_{*,t}^2(x)\leq \sigma_{\theta,t}^2(x)\leq M_0\sigma_{*,t}^2(x)
 \qquad(\theta\in\Theta,\ x\in\X).
\end{equation}
Refer to Appendix~\ref{app:operators} for the proof of \eqref{eq:varcomp}. Thus the true and fitted posterior variances vanish uniformly together.

Constants may depend on $\Theta,d,\nu,\lambda$ and on $C_\beta$ where relevant.  We use $O_{\mathrm{a.s.}}(b_T)$ for bounds that hold eventually with an almost surely finite random constant. The notation $o_{\mathrm{a.s.}}(b_T)$ indicates that the ratio to $b_T$ tends to zero almost surely.

\section{Convergence analysis with estimated covariance parameters}\label{sec:analysis}
In this section, we develop our convergence analysis in three main steps. We first establish that GP-UCB with sequential MLE achieves no-regret convergence. Having established convergence, we then investigate what determines its rate and identify the underestimation of the true optimum by the maximum acquisition value as the remaining quantity to control. This further motivates our analysis of how covariance parameter estimation affects the acquisition function and importantly under what conditions it does not
limit the regret rate. Finally, we discuss what these results suggest for the application of GP-UCB with sequential MLE in practice.

\textbf{Sketch of proof:} Our analysis starts from the classical GP-UCB regret argument. Since the fitted posterior may not provide valid confidence bounds, we instead relate the instantaneous regret to the underestimation of the optimum by the maximum acquisition value through the inequality $|r_t-o_t|\leq |a_t(x_t)-f(x_t)|$. To control the right-hand side, we exploit the analytic dependence
of GP predictions on covariance parameters and use an elliptical-potential argument to bound the cumulative prediction error under sequential MLE. We further use acquisition maximization and weighted averages of observations near the optimum to show that $o_t\to0$, which leads to no-regret convergence. For sufficiently smooth objectives, we sharpen the regret bound by exploiting the fact that evaluations with small regret lie within small regions around the optimum, where information gain can be bounded more tightly. It then remains to understand how covariance parameter estimation affects the acquisition. To this end, we separate the effects of estimating the marginal variance and length scale and relate posterior sensitivity to the information acquired about the covariance parameters.
Combining these results with the optimality of MLE allows us to identify sufficient conditions for achieving a quantitative
regret rate.

\subsection{No-regret convergence}\label{sec:regret}
The usual GP-UCB proof bounds regret using a confidence interval at every point. We cannot assume such intervals for the fitted GP. Instead, we bound the difference between regret and acquisition underestimation in Corollary~\ref{cor:gap}. Theorem~\ref{thm:prediction} controls the prediction errors in this difference. Section~\ref{sec:optimism} then shows that the exploration bonus forces posterior uncertainty and acquisition underestimation to vanish. These three steps lead to the following result.

\begin{theorem}\label{thm:regret}
Under the assumptions in Section~\ref{sec:setting}, sequential-MLE GP-UCB with $\beta_t=C_\beta\log(e+t)$, for any fixed $C_\beta>0$, satisfies
\[
 \frac{R_T}{T}\longrightarrow0\quad\Pstar\text{-a.s.},\qquad
 \frac{\mathrm{BR}_T}{T}\longrightarrow0.
\]
Moreover, $\sup_x\sigma_{*,t}(x)\to0$ and $o_t\to0$ almost surely.
\end{theorem}

\begin{insightremark}[Convergence without recovering the true covariance parameters]\label{rem:stability}
An interesting implication of Theorem~\ref{thm:regret} is that the difficulty of learning the covariance parameters need not
translate into a difficulty in optimizing the objective. While MLE aims to fit a statistical model to the collected observations, BO only needs the fitted model to guide the search effectively. Our analysis shows that sufficiently accurate sequential predictions together with appropriate exploration can achieve this purpose without establishing convergence of the covariance parameter estimates to their true values. From an optimization perspective, what matters is not necessarily whether the covariance parameters are accurately estimated, but whether the fitted GP provides sufficiently accurate predictions to guide the search.
\end{insightremark}

For known covariance parameters the standard proof uses optimism to remove the gap between $f^*$ and $a_t(x_t)$ \citep[Lemma~5.2]{srinivas2010}. Here we keep that gap explicitly. Since $a_t(x_t)=\max_x a_t(x)$, the positive-part map gives
\begin{equation}\label{eq:regretgap}
 |r_t-o_t|\leq |a_t(x_t)-f(x_t)|.
\end{equation}
Let $e_t=\widehat\mu_{t-1}(x_t)-\mu_{*,t-1}(x_t)$. Substituting the acquisition function bounds the right-hand side by
\begin{equation}\label{eq:regretcomponents}
 |e_t|+|f(x_t)-\mu_{*,t-1}(x_t)|+\sqrt{\beta_t}\,\widehat\sigma_{t-1}(x_t).
\end{equation}
The second term is a Gaussian prediction error and the third is the usual exploration bonus. Their sums can be bounded by information gain using the true posterior and \eqref{eq:varcomp}. The new term $|e_t|$ arises from estimating covariance parameters.

\begin{corollary}\label{cor:gap}
Under Theorem~\ref{thm:regret},
\[
 \E_*|R_T-\mathcal O_T|
 \leq C\sqrt T\log^2(e+T)+C\sqrt{T\gamma_T\log(e+T)}.
\]
The same right-hand orders bound $|R_T-\mathcal O_T|$ almost surely, with a possibly random constant.
\end{corollary}

Both remainder terms are sublinear. Asymptotic optimism implies $\mathcal O_T=o(T)$ almost surely and therefore suffices for no regret. We establish the predictive and exploratory properties below.

\subsubsection{Sequential predictive accuracy}\label{sec:prediction}
For a fixed $\theta$, let
$p_{\theta,t}=N\big(\mu_{\theta,t-1}(x_t),v_{\theta,t}\big)$, $v_{\theta,t}=\lambda+\sigma_{\theta,t-1}^2(x_t),$
and define the Kullback--Leibler (KL) divergence $D_t(\theta)=\KL(p_{*,t}\|p_{\theta,t})$ and
$e_t(\theta)=\mu_{\theta,t-1}(x_t)-\mu_{*,t-1}(x_t)$. MLE fits all past observations using the current estimate whereas BO predicts each successive observation using an updated estimate. We approximate the predictors with a common finite feature vector over the covariance parameters and apply the standard elliptical-potential argument from bandit analysis.

\begin{theorem}\label{thm:prediction}
For every predictable sampling rule in Section~\ref{sec:setting}, $T\geq2$ and $\delta\in(0,1)$, with probability at least $1-\delta$,
\[
 \sum_{t=1}^T D_t(\thh_{t-1})\leq C\log^4(eT/\delta).
\]
The sum is $O(\log^4(e+T))$ in expectation and almost surely. The same conclusions hold for $\sum_{t\leq T}e_t(\thh_{t-1})^2$.
\end{theorem}

The result controls prediction at the next evaluated point. It does not control the error of the fitted posterior relative to its shrinking standard deviation throughout the domain. The latter is studied in Section~\ref{sec:directions}.

We first bound prediction errors on the history used to compute the MLE. Let $b_i(\theta)=v_{\theta,i}-v_{*,i}$ and $\Lambda_t(\theta)=\mathcal L_t(\theta)-\mathcal L_t(\theta_*)$. The Gaussian predictive densities have variances in $[\lambda,\lambda+a_+]$. The negative log Hellinger affinity $H_i(\theta)=-\log\int\sqrt{p_{*,i}p_{\theta,i}}$ is therefore comparable to $e_i(\theta)^2+b_i(\theta)^2$. The likelihood-ratio martingale argument in Appendix~\ref{app:prediction} bounds $\Lambda_t(\theta)/2+\sum_{i\leq t}H_i(\theta)$ uniformly over $\Theta$. Since $\Lambda_t(\thh_t)\geq0$, we obtain the following with high probability for all $t\leq T$:
\begin{equation}\label{eq:history}
 \sum_{i\leq t}\{e_i(\thh_t)^2+b_i(\thh_t)^2\}\leq CL,
 \qquad L=\log(eT/\delta).
\end{equation}

The key step is to pass from \eqref{eq:history}, which uses the same estimate throughout the sum, to a bound for the changing estimates $\thh_{i-1}$. We show in Appendix~\ref{app:prediction} that GP predictions are analytic on a neighborhood of $\Theta$ whose size does not shrink with $t$. This follows by normalizing the observation covariance matrices by $A_{*,t}$. A Taylor expansion then approximates all prediction errors using the same finite-dimensional features:
\[
 e_i(\theta)=u_i^\top\psi_m(\theta)+r_i(\theta),\qquad
 \sup_\theta|r_i(\theta)|\leq T^{-2},\qquad
 D:=\dim\psi_m=O(L^2),
\]
with polynomial degree $m=O(L)$ on each rectangle; the same holds for $b_i$. For $V_{i-1}=D^{-1}I+\sum_{j<i}u_ju_j^\top$, \eqref{eq:history} bounds
$\psi_m(\thh_{i-1})^\top V_{i-1}\psi_m(\thh_{i-1})$ by $CL$. We also use scalar Gaussian martingale bounds on a spatial grid and transfer them through the likelihood ratio. This bounds each fitted squared prediction error by $CL$. Cauchy--Schwarz and the elliptical-potential lemma \citep{abbasiyadkori2011} therefore give
\[
 |u_i^\top\psi_m(\thh_{i-1})|^2
 \leq CL\min\{1,u_i^\top V_{i-1}^{-1}u_i\},\qquad
 \sum_{i\leq T}\min\{1,u_i^\top V_{i-1}^{-1}u_i\}=O(DL).
\]
The two bounds contribute $O(L)\cdot O(DL)=O(L^4)$ since $D=O(L^2)$. The approximation errors are negligible. The same argument controls the predictive variance differences and hence the Gaussian KL divergence. The new ingredient is the common feature representation and the final summation is the standard bandit argument. Appendix~\ref{app:prediction} gives the proof and the probability bounds. Appendix~\ref{app:lower} shows that a fixed incorrect covariance scale can instead incur polynomial cumulative predictive divergence on a deterministic sequence.

\subsubsection{Uniform uncertainty reduction and acquisition optimism}\label{sec:optimism}
Likelihood maximization first gives
$
 \norm{\widehat\mu_t}_\infty=o\big(\sqrt{\log(e+t)}\big)
$ almost surely. For each fixed covariance parameter the sum of conditional variances of posterior mean updates from time $L$ to $t$ equals the decrease in posterior variance over that period. As $L$ increases, the remaining decrease tends to zero uniformly over the parameter and input spaces. We transfer the resulting Gaussian concentration bound to the MLE using its likelihood advantage over the true parameter (Appendix~\ref{app:optimism}). Write $S_t=\sup_x\sigma_{*,t}(x)$. Acquisition maximization and \eqref{eq:varcomp} imply
\[
 S_{t-1}\leq C\sigma_{*,t-1}(x_t)+
 \frac{C\norm{\widehat\mu_{t-1}}_\infty}{\sqrt{\beta_t}}.
\]
Posterior variance is nonincreasing in the number of observations. Squaring and averaging the preceding inequality and using the standard information-gain bound \citep{srinivas2010} gives
\[
 S_T^2\leq\frac1T\sum_{t\leq T}S_{t-1}^2
 \leq C\frac{\gamma_T}{T}+\frac C T\sum_{t\leq T}\frac{\norm{\widehat\mu_{t-1}}_\infty^2}{\beta_t}
 \longrightarrow0\quad\text{a.s.}
\]
Here $\gamma_T=o(T)$ for every $\nu>0$ and finite $d$. Thus GP-UCB reduces posterior uncertainty uniformly throughout $\X$ for every positive $C_\beta$.

To obtain acquisition optimism we fix a nonzero smooth weight function $0\leq h\leq1$ supported in a small interior region. Define $M_t(h)=\sum_{i\leq t}h(x_i)$ and $Q_t(h)=\sum_{i\leq t}h(x_i)^2$. Uniform uncertainty reduction forces $Q_t(h)\to\infty$. The GP regression equations bound the acquisition maximum below by the weighted observation average plus a correction. Before division by $M_t(h)$ the positive exploration term has order $\sqrt{\beta_{t+1}Q_t(h)}$. Likelihood control bounds the remaining term by $O_{\mathrm{a.s.}}(\sqrt{\log t})$. Thus the following holds eventually for every fixed $C_\beta>0$:
\[
 \max_xa_{t+1}(x)\geq
 \frac{\sum_{i\leq t}h(x_i)y_i}{M_t(h)}.
\]
The weighted noise average tends to zero. If the support of $h$ lies in an $\epsilon$-optimal region, the weighted function values are at least $f^*-\epsilon$. Taking a countable family of such weight functions and using continuity of $f$ proves $o_t\to0$.  Unlike the standard GP-UCB confidence argument, it does not require the fitted posterior to be calibrated. Only the deterministic weights(not the objective) must belong to the reproducing kernel Hilbert space (RKHS).

Finally, Theorem~\ref{thm:prediction} gives $\sum_{t\leq T}e_t^2=O_{\mathrm{a.s.}}(\log^4T)$. By Cauchy--Schwarz the first term of \eqref{eq:regretcomponents} sums to $O_{\mathrm{a.s.}}(\sqrt T\log^2T)$. The other two terms sum to $O_{\mathrm{a.s.}}(\sqrt{T\gamma_T\log(e+T)})$ by the usual Gaussian tail and information-gain arguments \citep[Lemmas~5.3--5.5]{srinivas2010}, with the variance comparison in \eqref{eq:varcomp}. Consequently, we have
\[
 R_T\leq \mathcal O_T+O_{\mathrm{a.s.}}\bigl(\sqrt T\log^2T+\sqrt{T\gamma_T\log(e+T)}\bigr).
\]
All terms are $o(T)$ since $o_t\to0$ and $\gamma_T=\widetilde O(T^{d/(2\nu+d)})$. Bayesian expected no regret follows by dominated convergence using $R_T/T\leq2\norm f_\infty$ and integrability of the GP supremum. Appendix~\ref{app:fullregret} establishes the separate expected comparison of Corollary~\ref{cor:gap}.

\subsection{Regret characterization through acquisition optimism}\label{sec:quantitative}
Corollary~\ref{cor:gap} shows that cumulative regret is closely related to the accumulated acquisition underestimation. The
remaining challenge in obtaining a sharper regret rate is to control the contribution of posterior uncertainty more precisely.
The global information-gain bound used in the corollary does not fully exploit where the evaluations are made. In particular, for Mat\'ern sample paths with $\nu>2$, the maximizer is almost surely unique and the objective has local quadratic growth around
it. Consequently, evaluations with small regret must lie in a small neighborhood of the maximizer. We exploit this property by
grouping evaluations according to their regret and bounding the information gain within the corresponding neighborhoods. This
localization produces a sharper regret comparison in which cumulative regret and accumulated acquisition underestimation differ only by an almost-sure $O(\sqrt{T}\log^2 T)$ remainder.

For $\nu>2$, almost every sample path has a unique maximizer $x^*$ and admits constants $C_f<\infty$ and $\epsilon_f>0$ such that
\begin{equation}\label{eq:geometry}
 \{x\in\X:f^*-f(x)\leq\epsilon\}
 \subseteq B(x^*,C_f\sqrt\epsilon),\qquad 0<\epsilon\leq\epsilon_f.
\end{equation}
This follows from uniqueness and local quadratic decrease on the cube, including boundary maximizers \citep[Lemma~2 and Appendix~E.1, Lemma~22]{iwazaki2026}. Besides, Appendix~\ref{app:localized} gives the implication.

\begin{theorem}\label{thm:localized}
Under Theorem~\ref{thm:regret}, suppose $\nu>2$. For every fixed $\eta>0$,
\begin{align*}
 R_T&\leq(1+\eta)\mathcal O_T+O_{\mathrm{a.s.}}(\sqrt T\log^2(e+T)),\\
 \mathcal O_T&\leq(1+\eta)R_T+O_{\mathrm{a.s.}}(\sqrt T\log^2(e+T)).
\end{align*}
In particular,
\[
 R_T=O_{\mathrm{a.s.}}(\sqrt T\log^2T)
 \quad\Longleftrightarrow\quad
 \mathcal O_T=O_{\mathrm{a.s.}}(\sqrt T\log^2T).
\]
\end{theorem}

\begin{insightremark}[Acquisition optimism and the regret rate]\label{rem:optimism}
An important insight from Theorem~\ref{thm:localized} is that fast optimization does not require the acquisition function to remain optimistic at every iteration. Occasional underestimation of the true optimum does not necessarily prevent fast regret
convergence. What matters is how much these underestimations accumulate across BO iterations. This is in fact a weaker requirement than maintaining a valid upper confidence bound over the entire search domain at every iteration. The quality of the fitted GP should therefore be judged not only by whether its acquisition function is optimistic at each iteration, but also by the cumulative effect of any underestimation on optimization performance.
\end{insightremark}

Let $L=\log(e+T)$. On a common probability-one event,
\[
 |r_t-o_t|\leq |e_t|+C(\omega)\sqrt L\,\sigma_{*,t-1}(x_t),\qquad
 \sum_{t\leq T}e_t^2=O_{\mathrm{a.s.}}(L^4).
\]
Consider the rounds with $r_t>(1+\eta)o_t$. Either $r_t\leq C_\eta|e_t|$ or $r_t\leq C_\eta(\omega)\sqrt L\,\sigma_{*,t-1}(x_t)$. The former rounds contribute at most $O_{\mathrm{a.s.}}(\sqrt T L^2)$ to cumulative regret. Group the latter rounds into gap bins $[\epsilon,2\epsilon)$. For small $\epsilon$, their points lie in a ball of radius $C_f\sqrt{2\epsilon}$ by \eqref{eq:geometry}.

For a ball $B_r$ of radius $r$, finite-rank approximation bounds the eigenvalues of the observed Mat\'ern kernel matrix. Substituting this bound into the usual log-determinant expression for information gain gives
\begin{equation}\label{eq:localgain}
 \gamma_m(B_r\cap\X)\leq C\left\{\log(e+m)+(mr^{2\nu})^{d/(2\nu+d)}\right\},
\end{equation}
where $\gamma_m(A)$ is the maximum information gain to $A$. Deleting other evaluations increases the posterior variances at the retained locations. Their sum is bounded by the information gain of this subsequence. Write $\alpha=d/(2\nu+d)$, and then the number $m$ of rounds in a gap bin satisfies
\[
 m\epsilon^2\leq C_\eta(\omega)L\{L+(m\epsilon^\nu)^\alpha\},
\]
and hence
\[
 m\leq C_\eta(\omega)\left\{L^2\epsilon^{-2}
       +L^{1/(1-\alpha)}\epsilon^{-q}\right\},\qquad
 q=2+\frac d\nu-\frac d2<2.
\]
Summing dyadic bins above $L/\sqrt T$ and bounding smaller gaps directly gives an uncertainty contribution $O_{\mathrm{a.s.}}(\sqrt T L)$. For the reverse comparison, bin $o_t$ on rounds with $o_t>(1+\eta)r_t$. The selected points still satisfy $r_t<2\epsilon$, so the same argument applies directly. Appendix~\ref{app:localized} shows the local information bound and completes both summations.

It is worth mentioning that the comparison is pathwise; an expected rate of the same order would require further control of the random geometric constants. It identifies the quantity determining the target rate without asserting that this rate fails along a sequential-MLE GP-UCB trajectory. We next investigate how covariance estimation affects this quantity.

\subsection{Covariance estimation and acquisition optimism}\label{sec:directions}
Theorem~\ref{thm:localized} shows that achieving near-square-root regret reduces to controlling the accumulated acquisition underestimation $\mathcal O_T$. We therefore investigate next when covariance parameter estimation can lead to such underestimation
and when its effect can be controlled. To achieve this, we proceed in three steps. We first characterize how estimation errors in the marginal variance and length scale affect posterior predictions. We then examine how this effect depends on posterior sensitivity and
the information about covariance scale acquired from observations. Finally, by exploiting the likelihood-maximizing property of
sequential MLE, we derive sufficient conditions under which the acquisition becomes eventually optimistic.

\subsubsection{Posterior sensitivity to covariance estimation}
For fixed Mat\'ern smoothness the combination $c=a\ell^{-2\nu}$ determines the leading coefficient of the kernel's high-frequency spectral density. Write $c_*=a_*\ell_*^{-2\nu}$ and $\widehat c_t=\widehat a_t\widehat\ell_t^{-2\nu}$. In low-dimensional fixed-domain theory, it is called the microergodic parameter: increasingly dense observations can distinguish different values of this combination even when they cannot separate the marginal variance and length scale \citep{zhang2004}. Its statistical role is therefore established as is. Our question is how errors in $c$ affect posterior predictions under adaptive sampling, relative to the shrinking posterior standard deviation.

Write $K_t=K_{*,t}$ and $A_t=K_t+\lambda I$, and let $\mu_t=\mu_{*,t}$. Define the normalized mean discrepancy and the sensitivity term
\[
 \Delta_t=\sup_x\frac{|\widehat\mu_t(x)-\mu_t(x)|}{\sigma_{*,t}(x)},\qquad
 W_t=\lambda Y_t^\top K_tA_t^{-3}Y_t.
\]
The normalization compares the fitted mean error with the uncertainty scale used by GP-UCB. The quantity $W_t$ also has a direct posterior interpretation. With $w_t=A_t^{-1}Y_t$, it is the conditional variance of $w_t^\top f(X_t)$ given $\mathcal F_t$. For the auxiliary covariance family $k_\eta=\eta k_*$, differentiating the GP posterior mean derives
\[
 \dot\mu_t(x):=\left.\frac{\partial\mu_{\eta,t}(x)}{\partial\eta}\right|_{\eta=1}
 =\lambda k_{*,t}(x)^\top A_t^{-2}Y_t,\qquad
 \frac{|\dot\mu_t(x)|}{\sigma_{*,t}(x)}\leq\sqrt{W_t}.
\]
The inequality is the usual covariance Cauchy--Schwarz inequality: $\dot\mu_t(x)$ equals the posterior covariance between $f(x)$ and $w_t^\top f(X_t)$. Thus $W_t$ bounds the sensitivity of the posterior mean to a change in covariance scale relative to posterior uncertainty.

The proof below separates a change in $c$ from a change in length scale that preserves $c$. Posterior variance comparison and Cauchy--Schwarz control the first by $|c-c_*|\sqrt{W_t}$. The Mat\'ern spectral densities will agree to leading order at high frequencies when $c$ is fixed. For $d\leq3$ the remaining difference decays sufficiently fast to make the normalized mean discrepancy vanish under uniform uncertainty reduction. Appendix~\ref{app:directions} makes this argument uniform over the changing estimates.

\begin{theorem}\label{thm:directions}
Assume $\sup_x\sigma_{*,t}(x)\to0$ almost surely under a predictable sampling rule. For arbitrary history-dependent estimates $\thh_t\in\Theta$, if $d\leq3$ then
\begin{equation}\label{eq:direction}
 \Delta_t\leq C|\widehat c_t-c_*|\sqrt{W_t}+\zeta_t,
 \qquad \zeta_t\to0\text{ a.s.},\quad \E_*\zeta_t^2\to0.
\end{equation}
For every finite $d$,
\begin{equation}\label{eq:vardir}
 \sup_x\left|\frac{\widehat\sigma_t^2(x)}{\sigma_{*,t}^2(x)}-1\right|
 \leq C|\widehat c_t-c_*|+\epsilon_t,
 \qquad \epsilon_t\to0\text{ a.s.}
\end{equation}
The remainders can be chosen uniformly over the candidate parameter family.
\end{theorem}

Thus errors that preserve $c_*$ have a vanishing effect on the normalized posterior mean for $d\leq3$. If $\widehat c_t$ merely approaches $c_*$, its effect on the posterior mean is instead controlled by $|\widehat c_t-c_*|\sqrt{W_t}$. Convergence of the estimate alone is insufficient to deduce that this product vanishes. The variance conclusion has no corresponding sensitivity factor.

\begin{corollary}\label{cor:direction}
For $d\leq3$ under uniform posterior uncertainty reduction, if $\widehat c_t=c_*$ for all $t$ and $\inf_t\beta_t>0$, then
\[
 \sup_x\frac{|a_t(x)-a_t^*(x)|}{\sqrt{\beta_t}\sigma_{*,t-1}(x)}\longrightarrow0\quad\text{a.s.}
\]
More generally, if $|\widehat c_t-c_*|\sqrt{W_t}=o(\sqrt{\log(e+t)})$ almost surely, GP-UCB with a sufficiently large deterministic $C_\beta$ satisfies
\[
 R_T=O_{\mathrm{a.s.}}\!\left(\sqrt{T\gamma_T\log(e+T)}\right).
\]
\end{corollary}

The first conclusion follows from \eqref{eq:direction}--\eqref{eq:vardir}. For the second, the assumed bound on the estimation--sensitivity product makes $\Delta_{t-1}=o_{\mathrm{a.s.}}(\sqrt{\log(e+t)})$. The oracle Gaussian confidence bound and \eqref{eq:varcomp} then give $|f(x)-\widehat\mu_{t-1}(x)|\leq\sqrt{\beta_t}\widehat\sigma_{t-1}(x)$ uniformly in $x$ for all sufficiently large $t$. The standard GP-UCB argument \citep[Lemmas~5.2--5.4]{srinivas2010} now gives the stated regret rate. Appendix~\ref{app:directions} verifies the uniform confidence bound for our continuous domain. 

\subsubsection{Covariance information and posterior sensitivity}
The bound in \eqref{eq:direction} makes the required estimation accuracy depend on $W_t$. To understand whether learning the objective reduces this sensitivity, define
$n_t=\tr(K_tA_t^{-1})$ and $q_t=\tr[(K_tA_t^{-1})^2]$. Let $E_t=n_t-\frac12q_t$.
If $\kappa_j$ are the eigenvalues of $K_t$ and $p_j=\kappa_j/(\kappa_j+\lambda)$, then $n_t=\sum_jp_j$ and $q_t=\sum_jp_j^2$. Each $p_j$ lies in $[0,1)$ and measures how well one kernel-matrix component is learned relative to the noise level. The usual effective dimension $n_t$ aggregates these contributions, and $n_t/2\leq E_t\leq n_t$. These are measures of posterior uncertainty reduction.

To quantify information about covariance scale we use the same auxiliary family $k_\eta=\eta k_*$ and hold the length scale fixed. Let $v_{\eta,i}=\lambda+\sigma_{\eta,i-1}^2(x_i)$. Here dots denote derivatives with respect to $\eta$ at $\eta=1$ for the fixed observed history. The standardized prediction residuals $Z_i=\frac{y_i-\mu_{i-1}(x_i)}{\sqrt{v_{*,i}}}$ are independent standard Gaussian. Differentiating each Gaussian predictive log density then gives the scale-likelihood score increment as
\[
 \Delta\mathcal S_i=
 \frac{\dot\mu_{i-1}(x_i)}{\sqrt{v_{*,i}}}Z_i
 +\frac{\dot v_i}{2v_{*,i}}(Z_i^2-1).
\]
Its accumulated conditional variance is therefore
\begin{equation}\label{eq:scaleinfo}
 \mathcal I_t=\sum_{i\leq t}
 \left\{\frac{\dot\mu_{i-1}(x_i)^2}{v_{*,i}}
 +\frac{\dot v_i^2}{2v_{*,i}^2}\right\}.
\end{equation}
This is the accumulated conditional Fisher information for the multiplicative scale $\eta$. Its two terms measure the information provided by changes in the predictive mean and variance. All terms are determined by ordinary GP posterior formulas. Appendix~\ref{app:operators} relates them to the representation used in the proofs.

The usual one-step GP updates give the conditional drift $\E_*[\Delta W_t\mid\mathcal F_{t-1}]=\Delta E_t-\Delta\mathcal I_t$, where $\Delta$ denotes the change in one round. Summing these updates will give $W_t=E_t-\mathcal I_t+M_t$ for a martingale $M_t$. Thus the information acquired about covariance scale enters with a negative sign. To obtain a pathwise comparison, we must also show that the fluctuations of $M_t$ are small relative to $E_t$. We prove this using modified posterior quadratic forms that control the conditional variance of $M_t$ (see Appendix~\ref{app:feedback} for details).

\begin{theorem}\label{thm:feedback}
For arbitrary predictable sampling and every $\varepsilon>0$,
\[
 W_t=E_t-\mathcal I_t
 +O_{\mathrm{a.s.}}\!\left(\sqrt{1+n_t}\log^{2+\varepsilon}(e+n_t)\right).
\]
If $n_t\to\infty$, then
\[
 \frac{W_t}{E_t}+\frac{\mathcal I_t}{E_t}\longrightarrow1\quad\text{a.s.}
\]
In particular, this applies to the trajectory of Theorem~\ref{thm:regret}.
\end{theorem}

For nonadaptive evaluation locations this distinction has a simple interpretation:
\[
 \E_* W_t=\sum_jp_j(1-p_j),\qquad
 \E_*\mathcal I_t=\frac12\sum_jp_j^2.
\]
A weak reduction of uncertainty ($p_j\ll1$) contributes order $p_j$ to sensitivity but only order $p_j^2$ to scale information. Many such reductions can therefore leave substantial sensitivity. This distinction is not excluded by uniform uncertainty reduction. For every noninteger $\nu>0$ Appendix~\ref{app:imbalance} constructs a deterministic evaluation sequence with $\sup_x\sigma_{*,t}(x)\to0$ for which the following holds along a subsequence:
\[
 \frac{q_t}{n_t}\to0,\qquad \frac{\mathcal I_t}{n_t}\to0,\qquad
 \frac{W_t}{n_t}\to1\quad\text{a.s.}
\]
The example establishes that learning the objective throughout the domain does not itself ensure comparable information about covariance scale. 

\subsubsection{Likelihood maximization and acquisition optimism}
The preceding bounds also apply to estimates other than MLE. Our purpose now is to use the likelihood-maximizing property to determine when estimation errors can make the acquisition underestimate the optimum. Define
$\widehat\eta_t=\widehat c_t/c_*$, $\rho(\eta)=\min(\eta,\eta^{-1}).$
The proof combines two restrictions. A shortfall requires the fitted mean error to overcome the exploration bonus, while likelihood maximization constrains how large that error can be when the observations contain substantial information about covariance scale.

\begin{theorem}\label{thm:mleoptimism}
Under Theorem~\ref{thm:regret}, suppose $d\leq3$ and the deterministic coefficient $C_\beta$ is sufficiently large. Almost surely, along all sufficiently late rounds with $o_{t+1}>0$,
\begin{align}
 (\widehat\eta_t-1)^2W_t&\geq\kappa\log(e+t),\label{eq:badenergy}\\
 \frac{\mathcal I_t}{E_t}&\leq1-\rho(\widehat\eta_t)+o(1),\label{eq:badinformation}
\end{align}
where $\kappa>0$ is deterministic and the remainder vanishes along those rounds. In particular, if $\widehat c_t\to c_*$ almost surely, then $\mathcal I_t/E_t\to0$ along any infinite subsequence with $o_{t+1}>0$.
\end{theorem}

For the first restriction, an eventual uniform oracle confidence bound and variance comparability imply
\[
 a_{t+1}(x)\geq f(x)+
 \bigl[b\sqrt{\log(e+t)}-\Delta_t\bigr]\sigma_{*,t}(x)
\]
for a deterministic $b>0$. Even though the largest acquisition value is below $f^*$, then $\Delta_t$ must exceed this exploration margin. Direct applying \eqref{eq:direction} gives \eqref{eq:badenergy}.

For the second restriction, the MLE has likelihood at least as large as that of the true parameters. Write $\widehat u_t=\widehat\eta_t-1$. The key likelihood comparison (\eqref{eq:mletradeoff} in Appendix~\ref{app:mleoptimism}) is
\[
 \widehat u_t^2\bigl[\rho(\widehat\eta_t)E_t-W_t\bigr]\leq \mathcal R_t,
\]
where $\mathcal R_t$ is bounded by $O_{\mathrm{a.s.}}(1+|\widehat u_t|\sqrt{(1+n_t)\log\log(e^e+n_t)})+o_{\mathrm{a.s.}}(1)\widehat u_t^2W_t$. This accounts for both the random likelihood score and the effect of estimating length scale. Along rounds with $o_{t+1}>0$, \eqref{eq:badenergy} and $W_t=O_{\mathrm{a.s.}}(n_t)$ imply $\widehat u_t^2 E_t\geq c(\omega)\log(e+t)$ eventually because $E_t\geq n_t/2$. Since $n_t\leq t$, division by $\widehat u_t^2E_t$ makes the remainder vanish. Hence $W_t/E_t\geq\rho(\widehat\eta_t)-o(1)$. Theorem~\ref{thm:feedback} now leads to \eqref{eq:badinformation}.

This necessary condition gives concrete sufficient conditions for the regret rate in Theorem~\ref{thm:localized}. Specifically, let
$\rho_0=\inf_{\theta\in\Theta}\rho(c/c_*)>0$. Either of the following conditions ensures eventual acquisition optimism almost surely:
\begin{enumerate}
\item $\liminf_t\mathcal I_t/E_t>1-\rho_0$ almost surely;
\item $\widehat c_t\to c_*$ and $\liminf_t\mathcal I_t/E_t>0$ almost surely.
\end{enumerate}
Indeed, either condition contradicts \eqref{eq:badinformation} along an infinite subsequence of positive shortfalls. Hence $\mathcal O_T=O_{\mathrm{a.s.}}(1)$. For $\nu>2$, Theorem~\ref{thm:localized} consequently gives
\[
 R_T=O_{\mathrm{a.s.}}(\sqrt T\log^2(e+T)).
\]

\begin{insightremark}[Learning the objective and its covariance parameters]\label{rem:balance}
Our analysis reveals that learning the objective and learning its covariance can progress at very different rates. Even when posterior uncertainty has been substantially reduced throughout the search domain, the observations may provide relatively little information about covariance scale. Consequently, increasingly accurate predictions of the objective do not necessarily imply that covariance estimation has become sufficiently accurate for optimization. In particular, by exploiting the optimality of MLE, we show that even when the estimate of $a\ell^{-2\nu}$ converges to its true value, persistent underestimation of the optimum by the acquisition function
requires covariance-scale information to become negligible relative to the information acquired about the objective. This explains why the effect of covariance estimation on optimization depends not only on estimation error but also on how the objective is learned during BO.
\end{insightremark}

\subsection{Implications for Bayesian optimization in practice}\label{sec:practice}
Our results suggest two practical considerations when applying GP-UCB with sequential MLE. First, practitioners should monitor
the estimated marginal variance and length scale jointly rather than interpreting their changes separately. In particular, tracking
$\widehat c_t=\widehat a_t\widehat\ell_t^{-2\nu}$ alongside these estimates can help identify compensating changes. The marginal variance and length scale may vary substantially while their combination remains nearly unchanged. Such variation alone is therefore not a reason to restart BO or conclude that the fitted GP is unreliable. However, one thing deserves highlight is that a stable value of $\widehat c_t$ does not establish that it is close to its true value. It could be viewed as a way to interpret changes in the fitted covariance parameters rather than as a criterion for stopping parameter estimation.

Second, practitioners should be cautious about reducing exploration based on the apparent quality of the fitted GP. Good predictive
accuracy at evaluated locations or stable covariance parameter estimates do not necessarily indicate that the acquisition function
adequately accounts for the unknown optimum. As Theorem~\ref{thm:localized} illustrates, fast regret convergence also depends on the accumulated underestimation of the optimum by the maximum acquisition value. Therefore, a good fit to the collected observations should not motivate switching from GP-UCB to posterior-mean maximization or reducing the exploration. 

\section{Conclusion}
This paper studies Bayesian optimization when GP covariance parameters are estimated sequentially by maximum likelihood. Our results highlight an important distinction between learning a statistical model and learning an objective for optimization. Recovering the true covariance parameters is not necessary for GP-UCB to achieve no-regret convergence. Instead, what matters is whether the fitted GP provides sufficiently accurate predictions to guide sampling and whether its acquisition function continues to account for the unknown optimum. This explains why sequential MLE can support successful optimization even when the estimated covariance parameters do not converge to their true values.

Our analysis also reveals why the effect of covariance estimation becomes more subtle when considering the convergence rate. Errors in the marginal variance and length scale can compensate for each other, while the effect of errors in their identifiable combination depends on posterior sensitivity. Moreover, reducing uncertainty about the objective does not necessarily provide comparable information about its covariance. Consequently, good predictive performance and accurate covariance estimation are not interchangeable, and neither alone determines how well the acquisition function guides subsequent evaluations.

An interesting direction for future research is to determine whether sequential MLE GP-UCB naturally acquires sufficient information about the covariance parameters to achieve the established regret rate.

\appendix
\section{Posterior identities under adaptive sampling}\label{app:operators}
We first derive posterior variance comparison from the usual GP linear-prediction formula, then introduce the common covariance representation needed for the uniform parameter comparisons. Write $s=\nu+d/2$. Up to a constant depending only on $\nu,d$ and the Fourier convention, the Mat\'ern spectral density is
$q_\theta(\omega)=C_{\nu,d}a\ell^{-2\nu} (2\nu\ell^{-2}+\norm\omega^2)^{-s}.$
The ratio $q_\theta/q_*$ is bounded between constants $0<m\leq M<\infty$ uniformly over $\Theta$ and $\omega$. For each realized sequence the GP linear-prediction variance can be written as the following minimization (\citealp[Proposition~3.12 and Eq.~(45)]{kanagawa2018}; substituting the minimizing weights gives \eqref{eq:posterior}):
\[
 \sigma_{\theta,t}^2(x)=\min_{w\in\mathbb R^t}
 \left\{k_\theta(x,x)-2w^\top k_{\theta,t}(x)
       +w^\top K_{\theta,t}w+\lambda\norm w^2\right\}.
\]
The kernel part of this expression is the spectral integral of
$|e^{i\omega^\top x}-\sum_{j\leq t}w_j e^{i\omega^\top x_j}|^2q_\theta(\omega)$.
It is therefore between $m$ and $M$ times its true-kernel counterpart. Including the noise term and minimizing over $w$ proves \eqref{eq:varcomp} with $m_0=\min(m,1)$ and $M_0=\max(M,1)$. This proof uses no conditioning on the realized location sequence.

For the comparisons between posterior means, let $\Hk$ be the RKHS of the true kernel and $\phi(x)=k_*(x,\cdot)$. Inner products below are in $\Hk$, and operator inequalities use positive-semidefinite order. The isometry sending $\phi(x)$ to $e^{i\omega^\top x}$ embeds the complexification of $\Hk$ into $L^2(q_* d\omega)$. Compress multiplication by $q_\theta/q_*$ to its closed image. The resulting bounded self-adjoint operator $B_\theta$ satisfies
\[
 k_\theta(x,z)=\ip{\phi(x)}{B_\theta\phi(z)},
 \qquad mI\preceq B_\theta\preceq MI.
\]
In particular, the candidate RKHSs contain the same functions and have uniformly equivalent norms. If $\Phi_tu=\sum_{i\le t}u_i\phi(x_i)$, then $K_{\theta,t}=\Phi_t^*B_\theta\Phi_t$. The Woodbury identity gives
\begin{align*}
 P_{\theta,t}
 &=B_\theta-B_\theta\Phi_tA_{\theta,t}^{-1}\Phi_t^*B_\theta
   =(B_\theta^{-1}+\lambda^{-1}\Phi_t\Phi_t^*)^{-1},\\
 \mu_{\theta,t}
 &=B_\theta\Phi_tA_{\theta,t}^{-1}Y_t
   =P_{\theta,t}\lambda^{-1}\Phi_tY_t.
\end{align*}
Here $\Phi_t^*g=(g(x_1),\ldots,g(x_t))^\top$ and the posterior mean is viewed as a function in $\Hk$. We have $\sigma_{\theta,t}^2(x)=\ip{\phi(x)}{P_{\theta,t}\phi(x)}$. The random objective is not assumed to belong to this RKHS. Set $P_t=P_{*,t}$ and $\mu_t=\mu_{*,t}$. Since $B_{\theta_*}=I$, inversion of the operator inequalities and subtraction of the posterior normal equations give
\begin{equation}\label{eq:comp}
 m_0P_t\preceq P_{\theta,t}\preceq M_0P_t,\qquad
 \mu_{\theta,t}-\mu_t=P_{\theta,t}(I-B_\theta^{-1})\mu_t.
\end{equation}
At fixed $c_*=a_*\ell_*^{-2\nu}$, write
$B_{c_*,\ell}=I+H_\ell$ and $L_\ell=I-(I+H_\ell)^{-1}$.
The auxiliary parameters $(c_*\ell^{2\nu},\ell)$ lie in a compact positive rectangle, so the same comparisons hold after a fixed enlargement of the constants if needed. Since $B_{c,\ell}=\eta(I+H_\ell)$ for $\eta=c/c_*$, we obtain
\begin{equation}\label{eq:split}
 \mu_{\theta,t}-\mu_t
 =(1-\eta^{-1})P_{\theta,t}\mu_t
 +\eta^{-1}P_{\theta,t}L_\ell\mu_t.
\end{equation}
These identities hold for every realized history.

The quantities used in Section~\ref{sec:directions} have the equivalent forms
\[
 W_t=\ip{\mu_t}{P_t\mu_t}
     =\lambda Y_t^\top K_{*,t}A_{*,t}^{-3}Y_t,
 \qquad n_t=\tr(I-P_t),\qquad q_t=\tr[(I-P_t)^2].
\]
Indeed, $P_t\Phi_t=\lambda\Phi_t A_{*,t}^{-1}$ and
$\mu_t=\Phi_t A_{*,t}^{-1}Y_t$; the nonzero eigenvalues of $I-P_t$ equal those of $K_{*,t}A_{*,t}^{-1}$. The usual latent posterior covariance matrix at the observed points is $\lambda K_{*,t}A_{*,t}^{-1}$. It follows that $W_t$ is the posterior variance of $w_t^\top f(X_t)$ for $w_t=A_{*,t}^{-1}Y_t$, as asserted in the main text. Differentiating the posterior formulas in the pure-scale family gives
\begin{align*}
 \dot\mu_t(x)&=\lambda k_{*,t}(x)^\top A_{*,t}^{-2}Y_t
              =\ip{\phi(x)}{P_t\mu_t},\\
 \dot\sigma_t^2(x)&=\sigma_{*,t}^2(x)
       -\lambda k_{*,t}(x)^\top A_{*,t}^{-2}k_{*,t}(x)
              =\ip{\phi(x)}{P_t^2\phi(x)}.
\end{align*}

For a fixed candidate $\theta$, the next location $x_i$ is known given $\mathcal F_{i-1}$. Sequential Gaussian conditioning therefore gives the candidate predictive density $p_{\theta,i}$ and the usual posterior formulas at every round. Successive Schur complements lead to
$e^{\mathcal L_t(\theta)}=\prod_{i=1}^t p_{\theta,i}(y_i).$
Because the history-to-action rule and the distribution of the independent random seed are the same under every model,
\[
 e^{\Lambda_t(\theta)}
 =\prod_{i=1}^t\frac{p_{\theta,i}(y_i)}{p_{*,i}(y_i)}
 =\frac{d\mathbb P_\theta|_{\mathcal F_t}}
        {d\mathbb P_*|_{\mathcal F_t}},
 \qquad
 \Lambda_t(\theta)=\mathcal L_t(\theta)-\mathcal L_t(\theta_*).
\]
This likelihood factorization does not assert that $Y_t$ is Gaussian conditional on the entire adaptive design.

Under the true model, let
\[
 v_{*,i}=\lambda+\sigma_{*,i-1}^2(x_i),\qquad
 Z_i=\frac{y_i-\mu_{*,i-1}(x_i)}{\sqrt{v_{*,i}}},\qquad
 h_i=\frac{P_{*,i-1}\phi(x_i)}{\sqrt{v_{*,i}}}.
\]
The variables $Z_i$ are independent standard Gaussians. Each is independent of $\mathcal F_{i-1}$ and $h_i$ is predictable. Gaussian updating gives
\[
 \mu_{*,i}=\mu_{*,i-1}+h_iZ_i,\qquad
 P_{*,i}=P_{*,i-1}-h_i\otimes h_i.
\]
Consequently,
\[
 \mu_{*,t}=\sum_{i\le t}h_iZ_i,\qquad
 I-P_{*,t}=\sum_{i\le t}h_i\otimes h_i,\qquad
 Y_t^\top A_{*,t}^{-1}Y_t=\sum_{i\le t}Z_i^2.
\]
In particular,
\[
 \frac{\dot\mu_{i-1}(x_i)}{\sqrt{v_{*,i}}}
 =\ip{\mu_{i-1}}{h_i},\qquad
 \frac{\dot v_i}{v_{*,i}}=\norm{h_i}^2.
\]
Thus the Fisher information in \eqref{eq:scaleinfo} is also
$\mathcal I_t=\sum_{i\leq t}\{\ip{\mu_{i-1}}{h_i}^2+\norm{h_i}^4/2\}$,
the form used in Appendix~\ref{app:feedback}. Direct likelihood differentiation gives
$\mathcal S_t=(\norm{\mu_t}^2-n_t)/2$.
For every fixed bounded self-adjoint operator $E$ the orthogonality of martingale increments implies
\begin{equation}\label{eq:trace}
 \E_*\ip{\mu_{*,t}}{E\mu_{*,t}}
 =\E_*\tr[E(I-P_{*,t})].
\end{equation}
The operator $E$ is fixed in this identity; substituting an estimate depending on the observations would require a separate argument. Finally let $u_j$ be the nonzero eigenvalues of $\lambda^{-1}\Phi_t\Phi_t^*$. Then
\[
 n_t=\tr(I-P_{*,t})
 =\sum_j\frac{u_j}{1+u_j}
 \le\sum_j\log(1+u_j)\le2\gamma_t.
\]

\section{Proof of sequential predictive accuracy}\label{app:prediction}
We prove Theorem~\ref{thm:prediction} for an arbitrary predictable sampling rule. Throughout this appendix,
$e_i(\theta)=\mu_{\theta,i-1}(x_i)-\mu_{*,i-1}(x_i)$, $b_i(\theta)=v_{\theta,i}-v_{*,i}$, $L=\log(eT/\delta).$
All predictive variances belong to the fixed interval $[\lambda,\lambda+a_+]$. The positive lower bound is important: the KL divergence here compares the distributions of the next noisy observation.

\subsection{Uniform analytic dependence on covariance parameters}
The Mat\'ern spectral ratio $q_z/q_*$ is analytic and uniformly bounded on a fixed complex neighborhood $\mathcal U$ of $\Theta$, uniformly in frequency. Choose this neighborhood so that $\operatorname{Re}(\ell^{-2})$ is bounded below by a positive constant, and define the powers in the spectral density using the holomorphic logarithm near the positive real axis. The spectral expression gives
\[
 \sup_\omega\left|\frac{q_z(\omega)}{q_*(\omega)}\right|\le C,
 \qquad
 \sup_\omega\left|\frac{q_z(\omega)-q_\theta(\omega)}{q_*(\omega)}\right|
 \le C\norm{z-\theta}
\]
for $z$ close to a real $\theta\in\Theta$.

Normalize the finite observation covariance matrices and cross-covariance vectors by the true observation covariance:
\[
 C_{z,t}=A_{*,t}^{-1/2}A_{z,t}A_{*,t}^{-1/2},\qquad
 b_{z,t}(x)=A_{*,t}^{-1/2}k_{z,t}(x),\qquad
 \xi_t=A_{*,t}^{-1/2}Y_t.
\]
Spectral Cauchy--Schwarz and $K_{*,t}\preceq A_{*,t}$ imply
\[
 \norm{C_{z,t}-C_{\theta,t}}
 \le\sup_\omega\left|\frac{q_z(\omega)-q_\theta(\omega)}{q_*(\omega)}\right|.
\]
Indeed, the corresponding matrix form is bounded by this spectral ratio times the product of the two $K_{*,t}$-norms. The same argument applies to a cross-covariance vector. For every $u\in\mathbb C^t$ we have
\[
 |u^*k_{z,t}(x)|
 \le C\left(\int\left|\sum_{j\le t}u_je^{-i\omega^\top x_j}\right|^2
                  q_*(\omega)\,d\omega\right)^{1/2}
       \left(\int q_*(\omega)\,d\omega\right)^{1/2}
 =C\sqrt{a_*\,u^*K_{*,t}u}.
\]
Consequently $\norm{b_{z,t}(x)}\le C\sqrt{a_*}$ independently of the history and $t$.

For real $\theta$, spectral comparison gives $C_{\theta,t}\succeq m_0I$. Shrinking $\mathcal U$ once makes $\norm{C_{z,t}-C_{\theta,t}}\le m_0/2$ for a nearest real parameter $\theta$. The usual inverse-perturbation bound therefore gives $\norm{C_{z,t}^{-1}}\le2/m_0$ uniformly in the history and $t$. The analytic extensions of the usual GP formulas are
\begin{align*}
 \mu_{z,t}(x)&=b_{z,t}(x)^\top C_{z,t}^{-1}\xi_t,\\
 \sigma_{z,t}^2(x)&=k_z(x,x)-b_{z,t}(x)^\top C_{z,t}^{-1}b_{z,t}(x).
\end{align*}
The transposes here do not conjugate parameter-dependent complex factors. These expressions are bounded by $C\norm{\xi_t}$ and $C$, respectively. Cauchy estimates give the same orders for their real parameter derivatives. Differentiating the Gaussian log likelihood in these normalized matrices also gives
\[
 \sup_{\theta\in\Theta}\norm{\nabla\Lambda_t(\theta)}
 \le C(t+\norm{\xi_t}^2).
\]
The trace term is at most $Ct$, and the quadratic term is at most $C\norm{\xi_t}^2$. Fix $0<\alpha<\min(\nu,1)$. Applying spectral Cauchy--Schwarz to differences of cross-covariance vectors gives
\[
 \norm{b_{z,t}(x)-b_{z,t}(x')}
 \le C\sqrt{k_*(x,x)+k_*(x',x')-2k_*(x,x')}
 \le C\norm{x-x'}^\alpha.
\]
Thus the posterior mean is $C\norm{\xi_t}$-H\"older in its prediction location, uniformly over the candidate parameters.

\subsection{Likelihood bounds for past observations}
The negative logarithm of the Hellinger affinity between the two Gaussian predictive distributions is
\[
 H_i(\theta)=\frac12\log
 \frac{v_{\theta,i}+v_{*,i}}{2\sqrt{v_{\theta,i}v_{*,i}}}
 +\frac{e_i(\theta)^2}{4(v_{\theta,i}+v_{*,i})}.
\]
On the common variance interval,
$H_i(\theta)\asymp e_i(\theta)^2+b_i(\theta)^2$, $D_i(\theta)\asymp e_i(\theta)^2+b_i(\theta)^2.$
For fixed $\theta$, the one-step predictive likelihood ratio satisfies
\[
 \E_*\!\left[
 \sqrt{\frac{p_{\theta,i}(y_i)}{p_{*,i}(y_i)}}
 \,\middle|\,\mathcal F_{i-1}\right]=e^{-H_i(\theta)}.
\]
Hence
$\exp\left\{\frac12\Lambda_t(\theta)+\sum_{i\le t}H_i(\theta)\right\}$
is a nonnegative martingale starting at one.

The innovation identity gives the following bound with probability at least $1-\delta/4$:
$\max_{t\le T}\norm{\xi_t}^2\le C(T+L).$
On this event, the preceding derivative bounds imply
$\norm{\nabla H_i}\le C(1+\norm{\xi_{i-1}}^2)$ and thus a bound $CT(T+L)$ on the gradient of the logarithm of the displayed martingale. Cover $\Theta$ by a deterministic mesh $\mathcal G$ of width $[CT(T+L)]^{-1}$. It has at most $C[T(T+L)]^2$ points. Ville's inequality and a union bound give an upper bound
$\log(4|\mathcal G|/\delta)=O(L)$ simultaneously over the mesh and $t\le T$. Interpolation costs at most a constant. Because $\Lambda_t(\widehat\theta_t)\ge0$, we obtain
\[
 \sum_{i\le t}\bigl[e_i(\widehat\theta_t)^2+b_i(\widehat\theta_t)^2\bigr]
 \le CL\qquad (t\le T).
\]
This includes $t=0$, with an empty sum. It is the historical bound \eqref{eq:history}; the estimate inside the sum is the estimate at time $t$.

\subsection{Bounds for individual fitted predictions}
For an event $A\in\mathcal F_t$, the likelihood-ratio identity gives
\[
 \Pstar\bigl(A\cap\{\Lambda_t(\theta)\ge-b\}\bigr)
 \le e^b\mathbb P_\theta(A).
\]
The same statement at a first crossing time follows by summing its disjoint finite values. We use this inequality to transfer bounds for a fixed candidate model to an estimate whose likelihood is at least that of the true parameter.

For each fixed $\theta,x$, ordinary GP updating makes $\mu_{\theta,t}(x)$ a martingale under $\mathbb P_\theta$. Its increments are conditionally centered Gaussian, and their conditional variances sum to
$k_\theta(x,x)-\sigma_{\theta,t}^2(x)\le a_+$. For every $t$ the scalar exponential-martingale bound therefore gives
$\mathbb P_\theta\bigl(|\mu_{\theta,t}(x)|>u\bigr) \le2e^{-u^2/(2a_+)}.$
Use the deterministic parameter mesh $\mathcal G$ above and a deterministic spatial mesh $\mathcal X_{T,\delta}$ of width $c(T+L)^{-1/(2\alpha)}$, with $c>0$ sufficiently small. Its cardinality is at most $C(T+L)^{d/(2\alpha)}$. For each fixed mesh pair and $t\le T$, the likelihood-transfer inequality gives
\[
 \Pstar\bigl(|\mu_{\theta,t}(x)|>u,\ \Lambda_t(\theta)\ge-1\bigr)
 \le2e\,e^{-u^2/(2a_+)}.
\]
The logarithm of the total number of these finite-time events is $O(L)$. A union bound with $u=C\sqrt L$ therefore controls them with failure probability at most $\delta/4$, after increasing $C$.

On the true-model innovation event, the parameter mesh point nearest to $\widehat\theta_t$ has $\Lambda_t\ge-1$. The parameter and spatial interpolation errors are each at most one, by the derivative and H\"older bounds above. It follows that
$\max_{t\le T}\norm{\widehat\mu_t}_\infty\le C\sqrt L$
with the stated additional failure probability. The oracle satisfies the same bound by the scalar martingale inequality and the spatial mesh directly. These probability estimates are applied only to finite-time, fixed-candidate events; the innovation event is used afterward for interpolation under the true law. Consequently,
$\max_{i\le T}|e_i(\widehat\theta_{i-1})|^2\le CL.$
The variance differences $b_i$ are uniformly bounded without a probability estimate.

\subsection{Cumulative sequential prediction error}
If both parameter intervals are degenerate, the fitted and true parameters coincide and the theorem is immediate. Otherwise, omit any degenerate coordinate; the formulas below are written for two varying coordinates. We use ordinary Taylor expansions on a fixed finite partition of the parameter rectangle. Choose $r_0>0$ so that the closed complex polydisc of coordinate radii $4r_0$ around every point of $\Theta$ lies in $\mathcal U$. Partition $\Theta$ into finitely many real rectangles with centers $z_r$ and positive coordinate half-widths $h_{r,1},h_{r,2}\le r_0$, for $1\le r\le N_0$. Assign shared boundary points to the rectangle of smallest index, and denote the resulting disjoint cells by $R_r$. Each rectangle is contained in the complex polydisc
$|z_j-z_{r,j}|\le2h_{r,j}$, whose distance from the boundary of $\mathcal U$ has a fixed positive lower bound. The partition and its boundary assignment are fixed in advance. Neither they nor $N_0$ depend on the observations or on $t,T$ and $\delta$.

For an analytic function $g$ bounded by $M$ on $\mathcal U$, its scaled Taylor coefficients satisfy
\[
 c_{r,jk}=
 \frac{h_{r,1}^jh_{r,2}^k}{j!k!}
 \partial_1^j\partial_2^k g(z_r),\qquad
 |c_{r,jk}|\le M2^{-j-k},
\]
by Cauchy's formula on the containing polydisc. Use the common features
\[
 \psi_{r,jk}(\theta)=\mathbf 1_{\{\theta\in R_r\}}
 \left(\frac{\theta_1-z_{r,1}}{h_{r,1}}\right)^j
 \left(\frac{\theta_2-z_{r,2}}{h_{r,2}}\right)^k,
 \qquad 0\le j,k\le m.
\]
The coefficient bound gives uniform truncation error $CM2^{-m}$ and coefficient squared norm at most $CM^2$. Moreover,
$D=N_0(m+1)^2=O(m^2)$ and $\sup_\theta\norm{\psi_m(\theta)}^2\le D$.

On the innovation event, apply this approximation to each $e_i$ with $M=C\sqrt{T+L}$ and to each $b_i$ with $M=C$. Choosing $m=\lceil C'L\rceil$ gives
\[
 g_i(\theta)=u_i^\top\psi_m(\theta)+r_i(\theta),\qquad
 \sup_\theta|r_i(\theta)|\le\epsilon:=T^{-2},\qquad
 \norm{u_i}^2\le C(T+L),
\]
where $g_i$ is either $e_i$ or $b_i$. Analyticity is what permits exponentially small approximation error with only $O(\log^2(eT/\delta))$ common features.

The remainder of the argument is deterministic. Suppose
$\sum_{j<i}g_j(\widehat\theta_{i-1})^2\le B$ and
$g_i(\widehat\theta_{i-1})^2\le U$. For
$V_{i-1}=D^{-1}I+\sum_{j<i}u_ju_j^\top,$
the historical bound implies
\[
 \norm{\psi_m(\widehat\theta_{i-1})}_{V_{i-1}}^2
 \le1+2B+2T\epsilon^2.
\]
Cauchy--Schwarz bounds the squared prediction by this quantity times
$u_i^\top V_{i-1}^{-1}u_i$. The individual bound gives an alternative upper bound $2U+2\epsilon^2$. Combining them,
\[
 |u_i^\top\psi_m(\widehat\theta_{i-1})|^2
 \le C(1+B+U+T\epsilon^2)
 \min\{1,u_i^\top V_{i-1}^{-1}u_i\}.
\]
For $\norm{u_i}^2\le A^2$, apply the deterministic elliptical-potential inequality \citep{abbasiyadkori2011}, with initial matrix $D^{-1}I$:
\[
 \sum_{i\le T}\min\{1,u_i^\top V_{i-1}^{-1}u_i\}
 \le2\log\frac{\det V_T}{\det V_0}
 \le2D\log(1+TA^2).
\]
Therefore the total squared prediction error is at most
$C(1+B+U+T\epsilon^2)D\log(1+TA^2)+2T\epsilon^2.$
Here $B,U=O(L)$, $D=O(L^2)$, $A^2=O(T+L)$ and $\epsilon=T^{-2}$, so this is $O(L^4)$. The coefficient vectors may depend on the entire realized sampling history; the deterministic inequality requires no independence assumption.

Apply the argument to both $e_i$ and $b_i$. Gaussian KL comparability then gives the probability bound in Theorem~\ref{thm:prediction}. At $i=1$ the mean discrepancy is zero and the variance discrepancy is bounded, so the arbitrary initial estimate causes no exception. Adjusting the constants allocates the remaining failure probability among the events above. The resulting tail bound has the form
\[
 \Pstar\left\{\sum_{i\le T}D_i(\widehat\theta_{i-1})>C(\log(eT)+u)^4\right\}\le e^{-u},\qquad u>0.
\]
Integrating it gives $\E_*\sum_{i\le T}D_i(\widehat\theta_{i-1})=O(\log^4(e+T))$. Taking $\delta=T^{-2}$ in the original probability bound and applying Borel--Cantelli gives the almost-sure conclusion. The same arguments apply to the sum of squared mean discrepancies.

\section{Proof of no-regret convergence}\label{app:optimism}\label{app:fullregret}
We prove Theorem~\ref{thm:regret} in four steps. First, the fitted posterior mean grows more slowly than the logarithmic exploration coefficient. This forces posterior uncertainty to vanish throughout the domain. A localized averaging argument then establishes asymptotic acquisition optimism. Finally, predictive stability converts these properties into no regret.

\subsection{Growth of the fitted posterior mean}
For an arbitrary predictable sampling rule and its sequential MLE, we claim
\begin{equation}\label{eq:sublog}
 \norm{\widehat\mu_t}_\infty
 =o(\sqrt{\log(e+t)})\qquad\Pstar\text{-a.s.}
\end{equation}
The $O(\sqrt{\log t})$ bound from Appendix~\ref{app:prediction} alone would not suffice for an arbitrarily small positive exploration coefficient. The sharper statement follows from the small remaining variation of each fixed-model posterior mean.

Use the spectral form of the variance minimization in Appendix~\ref{app:operators}. Its integrand before adding the noise term is $q_\theta(\omega)|e^{i\omega^\top x}-\sum_{j\le t}w_je^{i\omega^\top x_j}|^2$.
The spectral ratios have uniformly bounded derivatives, so
$|q_\theta-q_{\theta'}|\le C\norm{\theta-\theta'}q_\theta$.
Testing the minimizer for each parameter in the other minimization problem gives
$|\sigma_{\theta,t}^2(x)-\sigma_{\theta',t}^2(x)|\le C\norm{\theta-\theta'}$, uniformly in $t,x$. The same variational formula and the triangle inequality give
\[
 |\sigma_{\theta,t}(x)-\sigma_{\theta,t}(x')|
 \le\sqrt{k_\theta(x,x)+k_\theta(x',x')-2k_\theta(x,x')}
 \le C\norm{x-x'}^\alpha
\]
for any fixed $0<\alpha<\min(\nu,1)$. The bounded variances are therefore equicontinuous in $(\theta,x)$ uniformly in $t$. Along every realized sequence of locations they decrease in $t$. Use a finite covering of $\Theta\times\X$ and monotone convergence at its covering points to obtain
$V_L:=\sup_{\theta,x} \bigl[\sigma_{\theta,L}^2(x)-\sigma_{\theta,\infty}^2(x)\bigr] \longrightarrow0.$

For fixed $L,\theta,x$, under the candidate law the increments of $\mu_{\theta,t}(x)$ are conditionally centered Gaussian. Between times $L$ and $t$, their predictable quadratic variation is
$\sigma_{\theta,L}^2(x)-\sigma_{\theta,t}^2(x)$. For deterministic $u,v>0$ the exponential-martingale bound gives
\[
 \mathbb P_\theta\left(
 |\mu_{\theta,t}(x)-\mu_{\theta,L}(x)|>u,\quad
 \sigma_{\theta,L}^2(x)-\sigma_{\theta,t}^2(x)\le v
 \right)\le2e^{-u^2/(2v)}.
\]
Transfer this bound to the true law on $\{\Lambda_t(\theta)\ge-1\}$ as in Appendix~\ref{app:prediction}. Use deterministic meshes of width $t^{-q}$ in the parameter and spatial domains. Choose $q>2$ and $q\alpha>2$ with $0<\alpha<\min(\nu,1)$. The combined cardinality is $O(t^{q(d+2)})$. The innovation identity gives $\norm{\xi_t}=O(\sqrt t)$ almost surely. The likelihood interpolation error thus tends to zero. Eventually the mesh point nearest to $\widehat\theta_t$ has likelihood ratio at least $e^{-1}$. The mean interpolation errors also vanish.

Fix an integer $L$ and rational $v>0$. On $\{V_L\le v\}$, every mesh point has quadratic variation at most $v$. Taking $u=C\sqrt{v\log(e+t)}$ with $C$ large enough independently of $L,v$, a union bound and Borel--Cantelli give
\[
 \limsup_{t\to\infty}
 \frac{\norm{\widehat\mu_t-\mu_{\widehat\theta_t,L}}_\infty}
 {\sqrt{\log(e+t)}}\le C\sqrt v
 \quad\text{on }\{V_L\le v\},\quad\text{a.s.}
\]
This argument bounds an intersection with a deterministic variance-budget event; it does not condition on the future-dependent variable $V_L$. For each fixed $L$, the means $\mu_{\theta,L}$ are bounded uniformly in $\theta,x$ by continuity and compactness. Intersect over the countable choices of $L,v$. Since $V_L\to0$, arbitrarily small positive $v$ can be used by taking $L$ sufficiently large on each sample path. This proves \eqref{eq:sublog}.

\subsection{Uniform posterior variance reduction}
The argument in Section~\ref{sec:optimism} uses \eqref{eq:sublog} to bound the difference between the maximum posterior standard deviation and a constant times the standard deviation at $x_t$. Monotonicity and the standard variance summation then give $\sup_x\sigma_{*,t}(x)\to0$ almost surely. Equation~\eqref{eq:varcomp} makes this conclusion uniform over $\theta\in\Theta$. No additional concentration argument is needed.

\subsection{Asymptotic acquisition optimism}
Fix a nonzero smooth function $h$ supported in the interior of $\X$ with $0\le h\le1$, and define
$M_t(h)=\sum_{i\le t}h(x_i)$, $Q_t(h)=\sum_{i\le t}h(x_i)^2$, $U_{\theta,t}(h)=h(X_t)^\top A_{\theta,t}^{-1}Y_t.$
Such smooth functions belong to every Mat\'ern RKHS by the spectral characterization of these spaces \citep[Theorem~2.4 and Example~2.8]{kanagawa2018}. To control $U_{\theta,t}(h)$, write $h_t=h(X_t)$ and
\[
 J_{\theta,t}(h)=h_t^\top A_{\theta,t}^{-1}h_t,\qquad
 r_{\theta,i}^h=h(x_i)-k_{\theta,i-1}(x_i)^\top
                         A_{\theta,i-1}^{-1}h_{i-1}.
\]
Starting from $U_{\theta,0}(h)=J_{\theta,0}(h)=0$, the standard block-inverse update gives
\begin{align*}
 U_{\theta,i}(h)-U_{\theta,i-1}(h)
 &=\frac{r_{\theta,i}^h}{v_{\theta,i}}
       \bigl(y_i-\mu_{\theta,i-1}(x_i)\bigr),\\
 J_{\theta,i}(h)-J_{\theta,i-1}(h)
 &=\frac{(r_{\theta,i}^h)^2}{v_{\theta,i}}.
\end{align*}
For $w=A_{\theta,t}^{-1}h_t$, the reproducing property and Cauchy--Schwarz give
\[
 J_{\theta,t}(h)=w^\top h_t
 \le\norm h_{\mathcal H_\theta}\sqrt{w^\top K_{\theta,t}w}
 \le\norm h_{\mathcal H_\theta}\sqrt{J_{\theta,t}(h)}.
\]
Thus $J_{\theta,t}(h)\le\norm h_{\mathcal H_\theta}^2$.
Under $\mathbb P_\theta$, $U_{\theta,t}(h)$ is consequently a scalar martingale with conditionally Gaussian increments and total conditional variance at most $\norm h_{\mathcal H_\theta}^2$. Its exponential-martingale bound gives
\[
 \mathbb P_\theta\bigl(|U_{\theta,t}(h)|>u\bigr)
 \le2\exp\left\{-\frac{u^2}{2\norm h_{\mathcal H_\theta}^2}\right\}.
\]
Only the deterministic weight $h$ is required to belong to the RKHS; no such assumption is made on $f$.

To pass to the fitted parameter, note that
\[
 \widetilde h_t=A_{*,t}^{-1/2}h_t,\qquad
 \norm{\widetilde h_t}^2=J_{*,t}(h)\le\norm h_{\Hk}^2,\qquad
 U_{\theta,t}(h)=\widetilde h_t^\top C_{\theta,t}^{-1}\xi_t,
\]
where $C_{\theta,t},\xi_t$ are defined in Appendix~\ref{app:prediction}. Therefore
$\sup_\theta\norm{\nabla U_{\theta,t}(h)}\le C\norm h_{\Hk}\norm{\xi_t}$. Use a deterministic parameter mesh of width $t^{-2}$ and transfer the summable tail bounds with threshold $C\norm h_{\Hk}\sqrt{\log(e+t)}$ through the likelihood ratio. This gives
$|U_{\widehat\theta_t,t}(h)| =O_{\mathrm{a.s.}}(\sqrt{\log(e+t)}).$

The usual kernel ridge regression residual identity,
$Y_t-K_{\theta,t}A_{\theta,t}^{-1}Y_t=\lambda A_{\theta,t}^{-1}Y_t$, gives
\[
 \sum_{i\le t}h(x_i)\mu_{\theta,t}(x_i)
 =\sum_{i\le t}h(x_i)y_i-\lambda U_{\theta,t}(h).
\]
Also, Cauchy--Schwarz in the regularized RKHS inner product
$\norm g_{\mathcal H_\theta}^2+\lambda^{-1}\sum_{i\le t}g(x_i)^2$ gives the dual variance bound
\[
 \sigma_{\theta,t}(x)\ge
 \frac{h(x)}{\sqrt{\norm h_{\mathcal H_\theta}^2+Q_t(h)/\lambda}}.
\]
Applying it under the true model at a point where $h(x)>0$ shows that uniform uncertainty reduction forces $Q_t(h)\to\infty$. Hence $M_t(h)\to\infty$ as well. For every $t$ with $M_t(h)>0$, averaging acquisition values at the observed locations with weights $h(x_i)/M_t(h)$ gives
\begin{equation}\label{eq:bump}
\begin{split}
 \max_xa_{t+1}(x)\ge{}&
 \frac{\sum_{i\le t}h(x_i)y_i}{M_t(h)}\\
 &+\frac{1}{M_t(h)}\left[
 \frac{\sqrt{\beta_{t+1}}Q_t(h)}
 {\sqrt{\norm h_{\mathcal H_{\widehat\theta_t}}^2+Q_t(h)/\lambda}}
 -\lambda U_{\widehat\theta_t,t}(h)\right].
\end{split}
\end{equation}
The RKHS norms are uniformly comparable. As $Q_t(h)\to\infty$, the positive term in brackets is of order
$\sqrt{\log t}\sqrt{Q_t(h)}$, whereas the remaining term is $O_{\mathrm{a.s.}}(\sqrt{\log t})$. Thus the bracket is eventually nonnegative for any fixed positive $C_\beta$.

The weighted noise average converges to zero. Indeed, $h(x_i)/(1+M_i(h))$ is predictable and
\[
 \sum_i\frac{h(x_i)^2}{(1+M_i(h))^2}
 \le\sum_i\frac{h(x_i)}{(1+M_i(h))^2}
 \le\int_0^\infty(1+u)^{-2}\,du=1.
\]
The corresponding noise series is a martingale with summable conditional variances for the enlarged filtration $\sigma(U,f,\varepsilon_1,\ldots,\varepsilon_i)$, since each weight is determined before $\varepsilon_i$ is observed. Martingale convergence followed by Kronecker's lemma gives
$\sum_{i\le t}h(x_i)\varepsilon_i/M_t(h)\to0$ almost surely. It follows from \eqref{eq:bump} that
\[
 \liminf_{t\to\infty}\max_xa_t(x)
 \ge\inf_{x\in\operatorname{supp}h}f(x).
\]
Choose a countable deterministic family of such functions with rational centers and radii and arbitrarily small supports. For every continuous sample path and every $\epsilon>0$, one support lies inside an $\epsilon$-optimal neighborhood. This also holds for boundary maximizers, by using an interior neighborhood sufficiently close to the boundary. Intersecting the probability-one events over this family gives
\[
 \liminf_{t\to\infty}\max_xa_t(x)\ge f^*,
 \qquad o_t\longrightarrow0\quad\text{a.s.}
\]

\subsection{Almost-sure and Bayesian no-regret convergence}
Use \eqref{eq:regretgap}--\eqref{eq:regretcomponents}. The usual selected-point Gaussian confidence argument \citep[Lemma~5.5]{srinivas2010} gives $|f(x_t)-\mu_{*,t-1}(x_t)|\leq C\sqrt{\log(e+t)}\,\sigma_{*,t-1}(x_t)$ eventually almost surely: the conditional Gaussian tail probabilities are summable for sufficiently large deterministic $C$. This applies to the true posterior, not the fitted one. Theorem~\ref{thm:prediction} bounds the accumulated mean discrepancy by $O_{\mathrm{a.s.}}(\sqrt T\log^2(e+T))$ after Cauchy--Schwarz. Equation~\eqref{eq:varcomp} bounds the fitted exploration bonus by $\sqrt{M_0\beta_t}\sigma_{*,t-1}(x_t)$. Using the standard variance summation from Section~\ref{sec:setting} for the last two terms gives
\[
 \sum_{t\leq T}|r_t-o_t|
 \leq O_{\mathrm{a.s.}}(\sqrt T\log^2(e+T))
     +O_{\mathrm{a.s.}}(\sqrt{T\gamma_T\log(e+T)}).
\]
Since $o_t\to0$, Ces\`aro averaging gives $R_T/T\to0$. The supremum of the continuous Mat\'ern GP is integrable by Gaussian supremum bounds (its canonical metric is H\"older on a compact cube). Dominated convergence with $R_T/T\leq2\norm f_\infty$ gives $\mathrm{BR}_T/T\to0$.

For the expected comparison, apply Jensen and Cauchy--Schwarz to the expectation bound of Theorem~\ref{thm:prediction}: $\E_*\sum_{t\leq T}|e_t|\leq (T\E_*\sum_{t\leq T}e_t^2)^{1/2}$. The conditional expected absolute oracle error is $\sqrt{2/\pi}\,\sigma_{*,t-1}(x_t)$. The variance comparison and the same deterministic information-gain bound give
\[
 \E_*|R_T-\mathcal O_T|
 \leq C\sqrt T\log^2(e+T)+C\sqrt{T\gamma_T\log(e+T)}.
\]
This proves Corollary~\ref{cor:gap} without requiring integrability of the random constants in the almost-sure bound.

\section{Localized information gain and regret comparison}\label{app:localized}
We prove Theorem~\ref{thm:localized} by separating prediction errors from the posterior uncertainty at the selected locations. The latter can be bounded more sharply when the selected points lie near the optimum. Throughout this appendix, constants may depend on the fixed kernel parameters and dimension; a subscript $\omega$ additionally allows dependence on the realized sample path.

\subsection{Geometry of the near-optimal set}
For a Mat\'ern GP with $\nu>2$ the maximizer $x^*$ on $\X=[0,1]^d$ is almost surely unique. There are random constants $c_f,\rho_f>0$ such that
\[
 f^*-f(x)\geq c_f\norm{x-x^*}^2,
 \qquad x\in\X,\quad \norm{x-x^*}\leq\rho_f.
\]
The local quadratic inequality, including maximizers on the boundary of the cube, follows from Lemma~22 in Appendix~E.1 of \citet{iwazaki2026}; uniqueness is stated in Lemma~2 of that work. A nonunit marginal variance is handled by rescaling the GP. These are properties of the objective sample path and do not depend on the sampling policy.

For completeness, the local inequality implies the near-optimal-set inclusion in \eqref{eq:geometry}. Continuity and uniqueness on the compact domain ensure that the minimum of $f^*-f(x)$ outside the $\rho_f$-neighborhood is strictly positive whenever that set is nonempty. Choose $\epsilon_f$ smaller than this minimum. Every point with $f^*-f(x)\leq\epsilon\leq\epsilon_f$ then lies in the local neighborhood and satisfies
$\norm{x-x^*}\leq c_f^{-1/2}\sqrt\epsilon.$
Thus \eqref{eq:geometry} holds with $C_f=c_f^{-1/2}$, after decreasing $\epsilon_f$ if necessary. Only this inclusion is used below.

\subsection{Local information gain}
The information-gain and subsequence variance bounds below hold for every $\nu>0$ and fixed finite $d$. The restriction $\nu>2$ enters through the sample-path geometry used in the regret comparison.
For a subset $A\subseteq\X$, write
\[
 \gamma_m(A)=\sup_{z_1,\ldots,z_m\in A}
 \frac12\log\det\bigl(I+\lambda^{-1}k_*(z_{1:m},z_{1:m})\bigr).
\]
We establish the following bound uniformly over balls of bounded radius $r>0$:
\begin{equation}\label{eq:localgainappendix}
 \gamma_m(\X\cap B(x_0,r))
 \leq C\left[\log(e+m)+(mr^{2\nu})^{d/(2\nu+d)}\right].
\end{equation}
The logarithmic term accounts for the low-order variation of the GP within the ball; the second term decreases with the radius.

Use the stationary feature representation $x\mapsto e^{i\omega^\top x}$ in $L^2(q_*(\omega)\,d\omega)$, where $q_*$ is the Mat\'ern spectral density. Partition a cube of side $O(r)$ containing the ball into $M^d$ equal cells of side $h=O(r/M)$, with $M\geq1$ an integer. In each cell, use tensor polynomial interpolation of coordinate degree $k=\lfloor\nu\rfloor$. Its weights have uniformly bounded absolute sum and reproduce every polynomial of total degree at most $k$. Taylor expansion of the exponential and the bound on its modulus give a feature approximation error at most
$C\min\{(h\norm\omega)^{k+1},1\}.$
Since $k+1>\nu$, integrating its square against $q_*$ and splitting at $\norm\omega=h^{-1}$ bounds the squared feature error by $Ch^{2\nu}$. This also holds when $h\geq1$ by the bounded feature norm.

Project onto the span of the interpolation-node features from all cells. For any $m$ observation locations in the ball, the resulting orthogonal decomposition of their Gram matrix is
\[
 K=K_1+K_2,\qquad K_1,K_2\succeq0,\qquad
 \operatorname{rank}(K_1)\leq CM^d,\qquad
 \tr K_2\leq Cm(r/M)^{2\nu}.
\]
Interpolation nodes outside $\X$ are allowed in the stationary feature space: they are approximation features, not additional observations. Write the eigenvalues of a positive semidefinite matrix in decreasing order. To bound the $j$th eigenvalue, choose $M\asymp j^{1/d}$ so that $R:=\operatorname{rank}(K_1)\leq j/2$ for all sufficiently large $j$. Eigenvalue interlacing and the trace bound give
\[
 \lambda_j(K)\leq\lambda_{j-R}(K_2)
 \leq\frac{\tr K_2}{j-R}
 \leq Cmr^{2\nu}j^{-b},
 \qquad b=1+\frac{2\nu}{d}>1.
\]
The finitely many leading eigenvalues are at most $\tr K\leq Cm$. For the remaining eigenvalues, the elementary estimate
\[
 \sum_{j=1}^\infty\log(1+A j^{-b})
 \leq\int_0^\infty\log(1+A x^{-b})\,dx
 =C_b A^{1/b},\qquad A>0,
\]
follows by monotonicity and the change of variables $x=A^{1/b}u$; the integral is finite because $b>1$. Summing the logarithms of the eigenvalues therefore gives
\[
 \log\det(I+\lambda^{-1}K)
 \leq C\left[\log(e+m)+(mr^{2\nu})^p\right],
 \qquad p=\frac1b=\frac{d}{2\nu+d}\in(0,1),
\]
which proves \eqref{eq:localgainappendix}. Applying the same argument to a fixed ball containing $\X$ also gives $\gamma_m(\X)\leq Cm^p$, since $\log(e+m)\leq C m^p$.

For the localization argument, take any indices $t_1<\cdots<t_m$ with $x_{t_j}\in A\subseteq\X$. Denote the oracle posterior standard deviation based only on the first $j-1$ retained evaluations by $\widetilde\sigma_{j-1}$. Posterior variance monotonicity and the standard information-gain identity \citep[Lemmas~5.3--5.4]{srinivas2010} give
\[
 \sum_{j=1}^m\sigma_{*,t_j-1}^2(x_{t_j})
 \leq\sum_{j=1}^m\widetilde\sigma_{j-1}^2(x_{t_j})
 \leq C\gamma_m(A).
\]
Apply the identity to the realized subsequence as a deterministic list of locations. Thus selecting the indices using regret or acquisition shortfalls does not require predictability of that subsequence.

\subsection{Proof of the regret characterization}
Fix $\eta>0$. Work on the probability-one event on which Theorems~\ref{thm:prediction} and~\ref{thm:regret} hold together with the geometry above and the oracle Gaussian tail bounds. Put
$e_t=e_t(\thh_{t-1})$ and $L=\log(e+T)$.
The selected-point confidence bound established in Appendix~\ref{app:fullregret} holds for all $t$ after enlarging its constant to cover finitely many exceptions. Combining it with \eqref{eq:varcomp} and \eqref{eq:regretcomponents} gives
\begin{equation}\label{eq:comparisonpointwise}
 |r_t-o_t|\leq |e_t|+C_\omega\sqrt L\,\sigma_{*,t-1}(x_t),
 \qquad t\leq T,
 \qquad \sum_{t\leq T}e_t^2=O_{\mathrm{a.s.}}(L^4).
\end{equation}

For the first comparison, only indices with $r_t>(1+\eta)o_t$ can make a positive contribution to $R_T-(1+\eta)\mathcal O_T$. On these indices,
\[
 \frac{\eta}{1+\eta}r_t
 < r_t-o_t\leq |e_t|+C_\omega\sqrt L\,\sigma_{*,t-1}(x_t).
\]
They can thus be divided into indices satisfying $r_t\leq C_\eta|e_t|$ and the remaining indices, which satisfy $r_t\leq C_{\eta,\omega}\sqrt L\,\sigma_{*,t-1}(x_t)$. The total regret on the first set is at most
\[
 C_\eta\sum_{t\leq T}|e_t|
 \leq C_\eta\sqrt{T\sum_{t\leq T}e_t^2}
 =O_{\mathrm{a.s.}}(\sqrt T L^2).
\]

For the second set consider a gap bin $r_t\in[\epsilon,2\epsilon)$ with $2\epsilon\leq\epsilon_f$. Suppose it contains $m$ indices. By \eqref{eq:geometry}, their locations lie in $B(x^*,C_f\sqrt{2\epsilon})$. The subsequence variance bound and \eqref{eq:localgainappendix} imply
\[
 m\epsilon^2
 \leq C_{\eta,\omega}L\sum\sigma_{*,t-1}(x_t)^2
 \leq C_{\eta,\omega}L\bigl[L+(m\epsilon^\nu)^p\bigr].
\]
If the first term on the right is at least as large as the second, then $m\leq C_{\eta,\omega}L^2\epsilon^{-2}$. Otherwise, solving the inequality involving the second term gives
\[
 m\leq C_{\eta,\omega}L^{1/(1-p)}\epsilon^{-q},
 \qquad
 q=\frac{2-\nu p}{1-p}
   =2+\frac d\nu-\frac d2<2.
\]
Together,
\begin{equation}\label{eq:gapcountappendix}
 m\leq C_{\eta,\omega}
 \left[L^2\epsilon^{-2}
       +L^{1/(1-p)}\epsilon^{-q}\right].
\end{equation}

Set $\epsilon_0=L/\sqrt T$. Gaps below $\epsilon_0$ have total contribution at most $T\epsilon_0=\sqrt T L$. For dyadic bins above this cutoff and below the fixed local threshold, multiply \eqref{eq:gapcountappendix} by $2\epsilon$ and sum. The first term contributes $O_{\mathrm{a.s.}}(L^2/\epsilon_0)=O_{\mathrm{a.s.}}(\sqrt T L)$. The second contributes at most
\[
 O_{\mathrm{a.s.}}\!\left(
 L^{1/(1-p)}(1+\log T)\max\{1,\epsilon_0^{1-q}\}
 \right)=o_{\mathrm{a.s.}}(\sqrt T L),
\]
because $q<2$ and $d,\nu$ are fixed. For gaps above the local threshold, the global bound $\gamma_m(\X)\leq Cm^p$ gives
\[
 m\epsilon^2\leq C_{\eta,\omega}L m^p,
 \qquad
 m\leq C_{\eta,\omega}
 L^{1/(1-p)}\epsilon^{-2/(1-p)}.
\]
There are finitely many such dyadic bins on each path, since $r_t\leq2\norm f_\infty$; their total contribution is polylogarithmic in $T$. Combining these bounds with the prediction-error contribution proves
\[
 R_T\leq(1+\eta)\mathcal O_T+O_{\mathrm{a.s.}}(\sqrt T\log^2(e+T)).
\]

For the reverse comparison, retain only the indices with $o_t>(1+\eta)r_t$. Equation~\eqref{eq:comparisonpointwise} again splits the indices into two sets. The prediction error controls the first set and its contribution is $O_{\mathrm{a.s.}}(\sqrt T L^2)$. The remaining indices satisfy $o_t\leq C_{\eta,\omega}\sqrt L\,\sigma_{*,t-1}(x_t)$. Now form bins of $o_t\in[\epsilon,2\epsilon)$. Every selected point still satisfies $r_t<2\epsilon$, so the same near-optimal-set inclusion and variance argument give \eqref{eq:gapcountappendix}. The cutoff and dyadic summation are unchanged. The bins of larger acquisition shortfalls are also finitely many per path: the no-regret proof establishes $o_t\to0$, and the finitely many earlier acquisition shortfalls are finite. Hence
\[
 \mathcal O_T\leq(1+\eta)R_T+O_{\mathrm{a.s.}}(\sqrt T\log^2(e+T)),
\]
which completes the proof of Theorem~\ref{thm:localized}. The constants here are pathwise; the argument does not assert integrability of the random geometric constants or an expected regret bound of this order.

\subsection{Evaluation counts for fixed regret gaps}
For every $\nu>0$ and fixed finite $d$ we have the pointwise bound \eqref{eq:comparisonpointwise} together with the global information-gain bound and $o_t\to0$. For each fixed $\epsilon>0$, define
$N_T(\epsilon)=\sum_{t=1}^T\mathbf{1}_{\{r_t\geq\epsilon\}}.$
Choose an almost surely finite index $\tau_\epsilon$ such that $o_t<\epsilon/2$ for every $t>\tau_\epsilon$, and write
\[
 N_\epsilon(\omega)=\sum_{t\leq\tau_\epsilon}\mathbf{1}_{\{r_t\geq\epsilon\}},
 \qquad
 m=m_T(\epsilon)=\sum_{\tau_\epsilon<t\leq T}\mathbf{1}_{\{r_t\geq\epsilon\}}.
\]
Then $N_T(\epsilon)\leq N_\epsilon(\omega)+m$. On the rounds counted by $m$, we have $r_t-o_t\geq\epsilon/2$. Square and sum \eqref{eq:comparisonpointwise}. The predictive error and subsequence variance bounds then give
$m\epsilon^2\leq C_\omega\{L^4+L m^{d/(2\nu+d)}\}$, $L=\log(e+T).$
Consequently,
\[
 m\leq C_\omega\left\{\frac{L^4}{\epsilon^2}
              +\left(\frac L{\epsilon^2}\right)^{1+d/(2\nu)}\right\},
\]
and hence
\[
 N_T(\epsilon)\leq N_\epsilon(\omega)
 +C_\omega\left\{\frac{L^4}{\epsilon^2}
              +\left(\frac L{\epsilon^2}\right)^{1+d/(2\nu)}\right\}.
\]
The constant $C_\omega$ can be chosen independently of $\epsilon$, whereas the finite initial count $N_\epsilon(\omega)$ depends on the gap. Thus the number of evaluations with regret at least any fixed $\epsilon>0$ is polylogarithmic in $T$, for every $\nu>0$. This argument gives no quantitative control of $N_\epsilon(\omega)$ as $\epsilon\downarrow0$. Thus it provides neither a bound uniform in a shrinking gap nor by itself a bound $R_T=O_{\mathrm{a.s.}}(T^{1-\alpha})$ with fixed $\alpha>0$.

\section{Posterior sensitivity to covariance estimation}\label{app:directions}
The proof separates changes in the combined parameter $c=a\ell^{-2\nu}$ from changes in length scale that preserve $c$. We first establish the operator properties of the latter changes, then use the oracle posterior martingale to control their effect under adaptive sampling.

\subsection{Covariance perturbations at a fixed parameter combination}
The crucial property is the extra decay of the spectral density difference when $c=c_*$. We need to translate this decay into a bound uniform over all histories. Let $s=\nu+d/2$ and $I_\ell=[\ell_-,\ell_+]$. Identify $\Hk$ with the closure $\mathcal E_*$ of finite linear combinations of point masses on $\X$, with norm
$\norm u_{\mathcal E_*}^2=\int q_*(\omega)|\widehat u(\omega)|^2\,d\omega.$
Write $\langle\omega\rangle=(1+\norm\omega^2)^{1/2}$. Since $q_*(\omega)\asymp\langle\omega\rangle^{-2s}$ this norm is equivalent to the weighted Fourier norm defining $H^{-s}(\mathbb R^d)$. Its completion consists of distributions supported on $\X$: convergence in this norm implies convergence against smooth test functions and therefore preserves the support. The auxiliary family with $c=c_*$ and $\ell\in I_\ell$ may extend outside $\Theta$, but remains in a positive compact parameter set. All uniform covariance comparisons continue to hold on this enlarged set.

Let $\mathcal Uu=q_*^{1/2}\widehat u$, an isometry from $\mathcal E_*$ into $L^2(\mathbb R^d)$. Normalized Fourier evaluation is uniformly bounded on this space. Indeed, choose a smooth compactly supported $\chi$ equal to one near $\X$. Fourier duality and Cauchy--Schwarz give
\[
 |(\mathcal Uu)(\omega)|
 \leq Cq_*(\omega)^{1/2}\norm u_{\mathcal E_*}
 \left(\int\langle\xi\rangle^{2s}
          |\widehat\chi(\xi-\omega)|^2\,d\xi\right)^{1/2}
 \leq C\norm u_{\mathcal E_*}.
\]
The last inequality uses rapid Fourier decay of $\chi$ and
$\langle\xi\rangle\leq C\langle\omega\rangle\langle\xi-\omega\rangle$.
For an orthonormal basis $(e_j)$ of $\mathcal E_*$ Bessel's inequality therefore gives
$\sum_j|(\mathcal Ue_j)(\omega)|^2\leq C$ uniformly in $\omega$.

Write $B_{c_*,\ell}=I+H_\ell$ and
$r_\ell=q_{c_*,\ell}/q_*-1$. If $M_r$ denotes multiplication by $r$, then
$H_\ell=\mathcal U^*M_{r_\ell}\mathcal U$. The Mat\'ern spectral formula gives
$|r_\ell(\omega)|\leq C|\ell-\ell_*|\langle\omega\rangle^{-2}$, $|\partial_\ell r_\ell(\omega)|\leq C\langle\omega\rangle^{-2}.$
For any square-integrable multiplier $r$, Bessel's inequality and Tonelli's theorem therefore imply
\[
 \norm{\mathcal U^*M_r\mathcal U}_{\mathrm{HS}}^2
 \leq\norm{M_r\mathcal U}_{\mathrm{HS}}^2
 =\int |r(\omega)|^2\sum_j|(\mathcal Ue_j)(\omega)|^2\,d\omega
 \leq C\int |r(\omega)|^2\,d\omega.
\]
Here the Hilbert--Schmidt norm is the square root of the sum of squared norms of the operator applied to an orthonormal basis. Since $\int\langle\omega\rangle^{-4}\,d\omega<\infty$ for $d\leq3$, both $H_\ell$ and its length derivative are uniformly Hilbert--Schmidt in those dimensions.

For every finite $d$, truncating $r_\ell$ to a bounded frequency region gives a Hilbert--Schmidt operator by the same estimate. The operator norm of the omitted part is at most $\sup_{\norm\omega>R}|r_\ell(\omega)|$, which tends to zero uniformly in $\ell$. Hence $H_\ell$ is compact in every finite dimension. The spectral formulas also imply continuity in operator norm. For $d\leq3$ dominated convergence gives differentiability with continuous derivative in Hilbert--Schmidt norm. Uniform invertibility of $I+H_\ell$ now shows that
$L_\ell=I-(I+H_\ell)^{-1}$ is compact for all finite $d$, and that $L_\ell$ and $\partial_\ell L_\ell$ have the same uniform Hilbert--Schmidt bounds and regularity for $d\leq3$.

\subsection{Proof of Theorem~\ref{thm:directions}}
The decomposition \eqref{eq:split} holds for every realized history. For its first term, Cauchy--Schwarz and \eqref{eq:comp} imply
\[
 |\ip{\phi(x)}{P_{\theta,t}\mu_{*,t}}|
 \leq \sigma_{\theta,t}(x)\norm{P_{\theta,t}^{1/2}\mu_{*,t}}
 \leq C\sigma_{*,t}(x)\sqrt{W_t}.
\]
This gives the contribution $C|c-c_*|\sqrt{W_t}$ after normalization.

For the remaining term, assume $d\leq3$ and set
$G_t(\ell)=L_\ell\mu_{*,t}$ and
$G_t^{\prime}(\ell)=(\partial_\ell L_\ell)\mu_{*,t}$.
For each fixed $\ell$, these are Hilbert-space martingales. The trace identity \eqref{eq:trace} gives
$\sup_t\E_*\norm{G_t^{\prime}(\ell)}^2 \leq\norm{\partial_\ell L_\ell}_{\mathrm{HS}}^2.$
Thus $G_t^{\prime}(\ell)$ converges almost surely and in $L^2$. Doob's inequality and integration over the length-scale interval give
\[
 \E_*\int_{I_\ell}\sup_t\norm{G_t^{\prime}(\ell)}^2\,d\ell
 \leq4\int_{I_\ell}\norm{\partial_\ell L_\ell}_{\mathrm{HS}}^2\,d\ell<\infty.
\]
For each finite $t$ the processes are continuous in $\ell$ and take values in the separable space $\Hk$. Hence the parameter suprema are measurable. Fubini's theorem and dominated convergence imply that $G_t^{\prime}$ converges to a limit $G_\infty^{\prime}$ in $L^2(I_\ell;\Hk)$ almost surely and in mean square; pointwise convergence for almost every $\ell$ suffices here. Since $L_{\ell_*}=0$, we have
$G_t(\ell)=\int_{\ell_*}^{\ell}G_t^{\prime}(u)\,du.$
Defining $G_\infty$ by the same integral with $G_\infty^{\prime}$, Cauchy--Schwarz gives
\[
 \sup_{\ell\in I_\ell}\norm{G_t(\ell)-G_\infty(\ell)}^2
 \leq |I_\ell|\int_{I_\ell}\norm{G_t^{\prime}(u)-G_\infty^{\prime}(u)}^2\,du\longrightarrow0
\]
almost surely and in expectation. The same inequality and Doob's bound give
$\E_*\sup_{t,\ell}\norm{G_t(\ell)}^2<\infty$.
The limit $G_\infty$ is continuous. If $I_\ell$ is a singleton, $L_\ell=0$ and these conclusions hold directly.

Uniform posterior uncertainty reduction implies
$\norm{P_{*,t}^{1/2}\phi(x)}\to0$ for every $x$ on a common probability-one event. The feature span is dense in $\Hk$ and $\norm{P_{*,t}^{1/2}}\leq1$. It follows that $P_{*,t}^{1/2}\to0$ strongly. Since $G_\infty$ is continuous on the compact interval $I_\ell$, its image is compact. A finite-net argument gives convergence uniformly on that image. Combining this with $G_t\to G_\infty$ and \eqref{eq:comp}, we have
\[
 \sup_{\theta,\ell}\norm{P_{\theta,t}^{1/2}G_t(\ell)}\to0
 \quad\text{almost surely and in }L^2.
\]
Apply Cauchy--Schwarz to the second term of \eqref{eq:split} and divide by $\sigma_{*,t}(x)$ to obtain \eqref{eq:direction} with a uniform remainder.

For the variance statement, abbreviate $P=P_{*,t}$ and $\eta=c/c_*$. The resolvent identity gives
$P_{\theta,t}-P =P_{\theta,t}\bigl[(1-\eta^{-1})I+\eta^{-1}L_\ell\bigr]P.$
Using $\norm{P_{\theta,t}\phi(x)}\leq C\sigma_{*,t}(x)$ and
$\norm{P^{1/2}\phi(x)}=\sigma_{*,t}(x)$, we obtain
\[
 \frac{|\ip{\phi(x)}{(P_{\theta,t}-P)\phi(x)}|}{\sigma_{*,t}^2(x)}
 \leq C|c-c_*|+C\norm{L_\ell P^{1/2}}_{\mathrm{op}}.
\]
Finite-rank approximation shows that a compact operator times a uniformly bounded self-adjoint sequence converging strongly to zero also converges to zero in operator norm. A finite net in the operator-norm continuous family $\{L_\ell:\ell\in I_\ell\}$ makes this convergence uniform in $\ell$. This proves \eqref{eq:vardir} for every finite $d$.

\subsection{Uniform confidence bounds}
We follow the finite-grid confidence argument of \citet[Lemma~5.6]{srinivas2010}, but use H\"older continuity rather than an assumption on derivatives. A relative confidence bound requires an interpolation error small compared with the posterior standard deviation, which shrinks with $t$. Since $\norm{\Phi_t\Phi_t^*}\leq Ct$,
$P_{*,t}\succeq(1+Ct/\lambda)^{-1}I$, $\sigma_{*,t}(x)\geq c(1+t)^{-1/2}.$
For any $\alpha<\min(\nu,1)$, the feature map has a uniform H\"older bound. Consequently $\sigma_{*,t}(x)=\norm{P_{*,t}^{1/2}\phi(x)}$ has the same bound, uniformly in $t$. The true sample path has almost surely finite H\"older norm of exponent $\alpha$: apply Gaussian increment moments and Kolmogorov continuity with a slightly larger preliminary exponent. The oracle mean has H\"older constant $O(\sqrt t)$ almost surely, because
$\mu_{*,t}=\Phi_t A_{*,t}^{-1/2}\xi_t$,
$\norm{\Phi_t A_{*,t}^{-1/2}}\leq1$, and
$\norm{\xi_t}^2=\sum_{i\leq t}Z_i^2=O(t)$.

Choose a deterministic spatial grid of mesh $t^{-q}$ with $q\alpha>2$. The mean and sample-path interpolation errors are then $o(t^{-1/2})$ almost surely; standard-deviation interpolation is smaller still. At every grid point, the conditional oracle error is Gaussian with standard deviation $\sigma_{*,t}$. A sufficiently large deterministic multiple of $\sqrt{\log(e+t)}$ gives summable failure probabilities after a union bound over the polynomial-size grid. Apply Borel--Cantelli and extend the grid bound by interpolation using the lower bound on $\sigma_{*,t}$. This gives a deterministic constant $C_{\mathrm{or}}$ satisfying
\[
 |f(x)-\mu_{*,t}(x)|
 \leq C_{\mathrm{or}}\sqrt{\log(e+t)}\,\sigma_{*,t}(x)
 \qquad\text{for every }x\in\X
\]
for all sufficiently large $t$, almost surely.

For the second conclusion of Corollary~\ref{cor:direction}, its assumption and \eqref{eq:direction} give
$\Delta_{t-1}=o_{\mathrm{a.s.}}(\sqrt{\log(e+t)})$.
The triangle inequality therefore gives the following uniformly in $x$:
\begin{align*}
 |f(x)-\widehat\mu_{t-1}(x)|
 &\leq |f(x)-\mu_{*,t-1}(x)|
       +|\mu_{*,t-1}(x)-\widehat\mu_{t-1}(x)|\\
 &\leq\bigl[C_{\mathrm{or}}\sqrt{\log(e+t)}+\Delta_{t-1}\bigr]
             \sigma_{*,t-1}(x)\\
 &\leq\sqrt{\beta_t}\,\widehat\sigma_{t-1}(x)
\end{align*}
eventually almost surely, for any fixed $C_\beta>C_{\mathrm{or}}^2/m_0$. The last step uses
$\widehat\sigma_{t-1}\geq\sqrt{m_0}\sigma_{*,t-1}$ and $\Delta_{t-1}/\sqrt{\log(e+t)}\to0$. This is a simultaneous two-sided fitted confidence bound.

Given this confidence event, the standard GP-UCB bound \citep[Lemmas~5.2--5.4]{srinivas2010} gives $r_t\leq2\sqrt{\beta_t}\,\widehat\sigma_{t-1}(x_t)$. Its proof is deterministic once the fitted confidence interval holds. Summing from the almost surely finite onset of confidence and using \eqref{eq:varcomp} gives $R_T=O_{\mathrm{a.s.}}(\sqrt{T\gamma_T\log(e+T)})$ by Cauchy--Schwarz and the information-gain inequality. Earlier regrets have a finite sum. This completes Corollary~\ref{cor:direction}.

\section{Covariance information under adaptive sampling}\label{app:feedback}
The identity in Theorem~\ref{thm:feedback} follows from two steps. First, standard GP updates identify the conditional drift of $W_t$. Second, we prove that the centered sum of updates is $o(n_t)$ whenever $n_t\to\infty$. The second step is essential for adaptive sampling; an identity in expectation would not give the claimed pathwise information balance.

\subsection{Score identities and martingale decomposition}
The derivatives of the ordinary GP formulas in Appendix~\ref{app:operators} give
\[
 \left.\partial_\eta\mu_{\eta,t-1}(x_t)\right|_{\eta=1}
 =\sqrt{v_{*,t}}\,\ip{\mu_{t-1}}{h_t},
 \qquad
 \left.\partial_\eta v_{\eta,t}\right|_{\eta=1}
 =v_{*,t}\norm{h_t}^2.
\]
Here the realized history and its next selected location are held fixed when differentiating. The common predictable sampling rule therefore gives the one-step score
$\Delta\mathcal S_t =\ip{\mu_{t-1}}{h_t}Z_t+\tfrac12\norm{h_t}^2(Z_t^2-1).$
Its conditional variance is exactly the summand defining $\mathcal I_t$. Equivalently, differentiating the matrix likelihood
\[
 2\Lambda_t(u)=-\log\det(I+uF^*F)
   +u z^\top F^*F(I+uF^*F)^{-1}z,
 \qquad F=\Phi_tA_{*,t}^{-1/2},\quad z=A_{*,t}^{-1/2}Y_t,
\]
at $u=\eta-1=0$ we have $\mathcal S_t=(\norm{\mu_t}^2-n_t)/2$. This information is for the scale submodel with length scale held fixed.

Suppress the time subscript before update $i$ and write
$a_i=\ip\mu h$, $b_i=\ip\mu{Ph}$, $c_i=\norm h^2$ and $d_i=\ip h{Ph}$.
Expanding $P_i=P-h\otimes h$ and $\mu_i=\mu+hZ_i$ gives
\[
 \Delta W_i=-a_i^2+2(b_i-a_ic_i)Z_i+(d_i-c_i^2)Z_i^2,
 \qquad
 \Delta n_i=c_i,\quad \Delta q_i=2(c_i-d_i)+c_i^2.
\]
Taking conditional expectations identifies the drift and gives the exact identity
\[
 W_t=n_t-\tfrac12q_t-\mathcal I_t+M_t,
\]
where $M_0=0$ and
$\Delta M_i=2(b_i-a_ic_i)Z_i+(d_i-c_i^2)(Z_i^2-1).$
Since $0\preceq P_i\preceq I$ and $c_i\leq1$, the conditional variance of this increment is at most $C(a_i^2+b_i^2+c_i^2)$. The terms $a_i^2$ already appear in $\mathcal I_t$ and the terms $c_i^2$ are bounded by $c_i$. The difficult term is $b_i^2=\ip{\mu}{Ph}^2$: direct use of $\norm\mu^2\norm h^2$ can produce a quadratic rather than subquadratic bound in $n_t$. We next control it through a family of modified versions of $W_t$.

\subsection{Control of the conditional variance}
We need a bound on $\sum_i b_i^2$. A scalar perturbation of $P$ allows us to recover $b_i$ as a derivative of a quantity controlled by conditional drift. For $|\alpha|\leq1/2$, define
\[
 F_\alpha(P)=P(I+\alpha P)^{-1},\qquad
 V_{\alpha,i}=\ip{\mu_i}{F_\alpha(P_i)\mu_i},\qquad
 A_i(\alpha)=\ip\mu{(I+\alpha P)^{-1}h}.
\]
Sherman--Morrison gives
\[
 F_\alpha(P)-F_\alpha(P_i)
 =\frac{Rh\otimes Rh}{1-\alpha\ip h{Rh}},
 \qquad R=(I+\alpha P)^{-1}.
\]
The denominator is uniformly bounded and bounded away from zero. For $\alpha\geq0$ use $R\preceq I$ and $c_i\leq1$. For $\alpha<0$ the denominator is at least one. Conditional expectation of the quadratic update then gives
\[
 \E_*[\Delta V_{\alpha,i}\mid\mathcal F_{i-1}]
 \leq-c A_i(\alpha)^2+C c_i.
\]
Stop at $\tau_N=\inf\{i:n_i>N\}$ and include the crossing update. The indicator of retaining an update is predictable, and $n_{\tau_N}\leq N+1$ when the crossing occurs. Nonnegativity of $V_{\alpha,i}$ and finite truncation give
\[
 \E_*\sum_{i\leq\tau_N}A_i(\alpha)^2\leq C(N+1),
 \qquad
 \E_*\sup_{i\leq\tau_N}\norm{\mu_i}^2\leq4(N+1).
\]
The second bound is Doob's inequality applied to the stopped posterior-mean martingale. Both bounds extend to infinite stopping times by finite truncation.

To control $b_i=-A_i'(0)$ we expand $g_i(x)=A_i(x/2)$ in Chebyshev polynomials with coefficients $v_{ij}$. The resolvent is uniformly bounded on a fixed complex neighborhood, so a common Bernstein ellipse gives
$|v_{ij}|\leq C\rho^{-j}\norm\mu\norm h$ for some $\rho>1$. Integrating the previous bound in the Chebyshev weight and using Parseval and Tonelli gives
$\E_*\sum_{i\leq\tau_N}\sum_jv_{ij}^2\leq C(N+1).$
Since $|T_j'(0)|\leq j$, Cauchy--Schwarz bounds the square of the derivative of the first $m$ terms by $Cm^3\sum_jv_{ij}^2$. The remaining derivative has absolute value at most $C(m+1)\rho^{-m}\norm\mu\norm h$. Using $\sum_{i\leq\tau_N}c_i\leq N+1$ and the preceding maximal bound, we obtain
\[
 \E_*\sum_{i\leq\tau_N}b_i^2
 \leq C\bigl[m^3(N+1)+(m+1)^2\rho^{-2m}(N+1)^2\bigr].
\]
Taking $m\asymp\log(e+N)$ with a sufficiently large constant gives a bound of order $(N+1)\log^3(e+N)$.

\subsection{Almost-sure bounds for the remainder}
The variance and drift bounds at $\alpha=0$ together with Doob's inequality give $\E_*\sup_{i\leq\tau_N}|M_i|^2 \leq C(N+1)\log^3(e+N).$
For dyadic $N=2^j$, Markov's inequality at threshold $\sqrt N(j+1)^{2+\epsilon}$ has summable failure probabilities. Borel--Cantelli and interpolation between successive thresholds therefore give
\[
 M_t=O_{\mathrm{a.s.}}\bigl(\sqrt{1+n_t}\log^{2+\epsilon}(e+n_t)\bigr).
\]
If $n_t$ remains bounded, the stopped maximal estimate at any larger integer threshold gives a finite pathwise bound as well. Substitution in the exact identity proves Theorem~\ref{thm:feedback}.

Under uniform posterior uncertainty reduction, $P_t\to0$ strongly on the feature span and hence on $\Hk$. For every finite orthonormal collection, the corresponding diagonal entries of $I-P_t$ and $(I-P_t)^2$ converge to one. Since the Mat\'ern RKHS is infinite dimensional, this proves $n_t,q_t\to\infty$ and justifies the normalized limit used in Section~\ref{sec:directions}.

\section{Likelihood optimality and acquisition optimism}\label{app:mleoptimism}
We prove Theorem~\ref{thm:mleoptimism} on the probability-one event of uniform posterior uncertainty reduction from Theorem~\ref{thm:regret}. The proof first treats a pure change in covariance scale, then controls the additional effect of estimating length scale.

Suppress time indices when convenient and write
$C=I-P$, $F=\Phi_tA_{*,t}^{-1/2}$ and $z=A_{*,t}^{-1/2}Y_t$, so that $FF^*=C$ and $Fz=\mu$. For $\eta=1+u>0$, let $\Lambda_t^{\mathrm{sc}}(u)$ denote the log likelihood ratio against the truth for $k_\eta=\eta k_*$. These intermediate pure-scale models need not belong to $\Theta$: the common predictable sampling rule still defines their likelihood ratios. All scale ratios arising from candidate parameters lie in a fixed positive compact interval.

\subsection{Concentration of the scale score}
We cannot use a fixed-design concentration bound for the likelihood score because the locations depend on the observations. Instead we use the likelihood ratio for each fixed alternative. Let $p_j$ be the nonzero eigenvalues of $C$. For $|u|\leq1/2$, the Gaussian likelihood gives
\begin{align*}
 2\Lambda_t^{\mathrm{sc}}(u)
 &=2u\mathcal S_t+\sum_j\bigl[up_j-\log(1+up_j)\bigr]
   -u^2\ip{\mu}{C(I+uC)^{-1}\mu}\\
 &\geq2u\mathcal S_t-2u^2\norm\mu^2.
\end{align*}
For each fixed $u$, $\exp(\Lambda_t^{\mathrm{sc}}(u))$ is a mean-one likelihood-ratio martingale. On the dyadic range
$2^{j-1}\leq1+\norm\mu^2<2^j$, use both signs of
$u_j=\min\left\{\tfrac12,\sqrt{\log(e+j)/2^j}\right\}.$
Ville's inequality with log threshold $3\log(e+j)$ has summable failure probabilities over $j$. Outside these failures, the preceding lower likelihood bound controls the positive and negative parts of $\mathcal S_t$. The finitely many exceptional ranges also have finite bounds almost surely, because each fixed-parameter likelihood-ratio martingale has an almost surely finite supremum. Thus, uniformly in $t$,
\[
 |\mathcal S_t|
 =O_{\mathrm{a.s.}}\!\left(\sqrt{(1+\norm\mu^2)
                      \log\log(e^e+\norm\mu^2)}\right).
\]
Since $\norm\mu^2=n_t+2\mathcal S_t$ and $n_t\to\infty$, it follows that
\begin{equation}\label{eq:scorerate}
 \norm\mu^2/n_t\to1,
 \qquad
 |\mathcal S_t|=O_{\mathrm{a.s.}}\bigl(\sqrt{(1+n_t)\log\log(e^e+n_t)}\bigr).
\end{equation}
In particular, $W_t\leq\norm\mu^2=O_{\mathrm{a.s.}}(1+n_t)$.

\subsection{Likelihood comparison for covariance scale}
A local Taylor expansion at the true parameter would require a bound on the estimation error. We instead use an exact likelihood expression valid over the whole compact scale interval. For arbitrary $\eta$ in this interval, set
\[
 \alpha=-u/\eta,\qquad g_\alpha(s)=\frac{s}{1+\alpha s},\qquad
 T_\alpha=\sum_j\int_{1-p_j}^1g_\alpha(s)\,ds,
 \qquad V_\alpha=\ip\mu{P(I+\alpha P)^{-1}\mu}.
\]
The identities
\[
 I+uC=\eta(I+\alpha P),\qquad
 \log(1+up)-\frac{up}{\eta}
   =\frac{u^2}{\eta^2}\int_{1-p}^1g_\alpha(s)\,ds
\]
and the quadratic-term expansion
\[
 u\ip\mu{(I+uC)^{-1}\mu}
 =\frac{u}{\eta}\norm\mu^2+\frac{u^2}{\eta^2}V_\alpha
\]
give the exact representation
\begin{equation}\label{eq:scalecontrast}
 2\Lambda_t^{\mathrm{sc}}(u)=\frac{2u}{\eta}\mathcal S_t
              -\frac{u^2}{\eta^2}(T_\alpha-V_\alpha).
\end{equation}
The formula includes $u=0$ by continuity. On $[0,1]$, the factor $(1+\alpha s)^{-1}$ lies between $\min(1,\eta)$ and $\max(1,\eta)$. Since
$\sum_j\int_{1-p_j}^1s\,ds=n_t-\tfrac12q_t=E_t,$
we have $T_\alpha\geq\min(1,\eta)E_t$ and $V_\alpha\leq\max(1,\eta)W_t$. Consequently,
\begin{equation}\label{eq:scalelower}
 T_\alpha-V_\alpha
 \geq\max(1,\eta)\bigl[\rho(\eta)E_t-W_t\bigr].
\end{equation}
This comparison relates the likelihood penalty for a scale error to the remaining prediction sensitivity.

\subsection{Length-scale contributions to the likelihood}
We now show that the preceding scale comparison remains useful when the length scale is also estimated. The covariance difference at fixed $c$ is smoother than a scale change. Appendix~\ref{app:directions} shows that $H_\ell$ and its length derivative are uniformly Hilbert--Schmidt for $d\leq3$. The martingale argument for $L_\ell\mu_t$ applies to $H_\ell\mu_t$ as well, giving
$\sup_{t,\ell}\norm{H_\ell\mu_t}<\infty$ almost surely. We also require the centered quadratic-form bound
\begin{equation}\label{eq:centeredHS}
 \sup_{t,\ell}\left|\ip{\mu_t}{H_\ell\mu_t}
                         -\tr(H_\ell C_t)\right|<\infty
 \quad\text{almost surely}.
\end{equation}
For adaptive sampling let $\mathcal Z(h)$ be the centered Gaussian linear process on $\Hk$ with covariance $\E_*[\mathcal Z(h)\mathcal Z(g)]=\ip h g$. It realizes the objective as $f(x)=\mathcal Z(\phi(x))$. Its conditional mean and covariance are $\ip h{\mu_t}$ and $P_t$. For finite-rank self-adjoint $H$, the difference
$\ip{\mu_t}{H\mu_t}-\tr(HC_t)$ is the conditional expectation of the centered Gaussian quadratic form associated with $H$. The variance identity $2\norm H_{\mathrm{HS}}^2$ extends this centered quadratic form by $L^2$ continuity to Hilbert--Schmidt $H$. Finite-rank approximation proves the conditional-expectation identity; the trace against finite-rank $C_t$ is well defined.

Write $J_t(\ell)=\ip{\mu_t}{H_\ell\mu_t}-\tr(H_\ell C_t)$. Its derivative in $\ell$ is the same expression with $H_\ell$ replaced by $\partial_\ell H_\ell$, and hence is a scalar martingale. The Gaussian variance identity and Doob's inequality give
$\E_*\sup_t|\partial_\ell J_t(\ell)|^2 \leq8\norm{\partial_\ell H_\ell}_{\mathrm{HS}}^2.$
Since $H_{\ell_*}=0$, the fundamental theorem of calculus and Cauchy--Schwarz imply
\[
 \E_*\sup_{t,\ell}|J_t(\ell)|^2
 \leq |I_\ell|\int_{I_\ell}\E_*\sup_t|\partial_uJ_t(u)|^2\,du
 \leq8|I_\ell|\int_{I_\ell}\norm{\partial_uH_u}_{\mathrm{HS}}^2\,du<\infty.
\]
This proves \eqref{eq:centeredHS}; continuity makes the identities simultaneous over the parameter family and countably many times. If $I_\ell$ is a singleton, $H_\ell=0$ and the bound is immediate.

For a joint candidate, $\Lambda_t(\eta,\ell)$ denotes the log-likelihood ratio for $(a,\ell)=(\eta c_*\ell^{2\nu},\ell)$. Let $H=H_\ell$ and
$G_0=I+uF^*F$, $G=G_0+\eta F^*HF.$
The matrices and their inverses have uniform operator bounds, and $\norm{F^*HF}_{\mathrm{HS}}$ is uniformly bounded. Expanding the log determinant gives
\[
 \log\det G-\log\det G_0
 =\eta\tr\bigl(HC(I+uC)^{-1}\bigr)+O(1).
\]
Indeed, apply $|\log(1+x)-x|\leq Cx^2$ to the eigenvalues of $G_0^{-1/2}(G-G_0)G_0^{-1/2}$; adding one to these eigenvalues gives a fixed positive spectral interval.

Put $v=FG_0^{-1}z=(I+uC)^{-1}\mu$ and $R=FG^{-1}F^*\succeq0$. Two resolvent identities give
\[
 z^\top(G_0^{-1}-G^{-1})z
 =\eta\ip v{Hv}-\eta^2\ip{Hv}{RHv}.
\]
Dropping the nonpositive second term leads to
\[
 2\bigl(\Lambda_t(\eta,\ell)-\Lambda_t^{\mathrm{sc}}(u)\bigr)
 \leq\eta\left[\ip v{Hv}-\tr\bigl(HC(I+uC)^{-1}\bigr)\right]+O(1).
\]
To control the bracket, use
$v=\eta^{-1}(\mu+uPv)$ and $\norm{Pv}\leq C\sqrt{W_t}$.
The centered leading term is bounded by \eqref{eq:centeredHS}, and the cross term is $O_{\mathrm{a.s.}}(|u|\sqrt{W_t})$. The quadratic remainder is bounded by
$Cu^2W_t\norm{P^{1/2}HP^{1/2}}_{\mathrm{op}},$
because $\norm{P^{1/2}v}^2\leq CW_t$. Strong convergence of $P^{1/2}$ and compactness of the norm-continuous family $H_\ell$ make this operator norm vanish uniformly in $\ell$. Finally,
\[
 \left|\tr\left[H\bigl(\eta^{-2}C-C(I+uC)^{-1}\bigr)\right]\right|
 \leq C|u|\sqrt{q_t},
\]
by Hilbert--Schmidt Cauchy--Schwarz and
$|\eta^{-2}p-p/(1+up)|\leq C|u|p$.
Combining these bounds with \eqref{eq:scorerate} gives the following uniformly over the joint parameter family:
\begin{equation}\label{eq:nuisancecontrast}
 2\Lambda_t(\eta,\ell)
 \leq2\Lambda_t^{\mathrm{sc}}(u)+O_{\mathrm{a.s.}}(1+|u|\sqrt{1+n_t})
       +\epsilon_tu^2W_t,
 \qquad \epsilon_t\to0\quad\text{almost surely}.
\end{equation}

\subsection{Likelihood bounds under acquisition underestimation}
Set $\widehat u_t=\widehat\eta_t-1$. MLE optimality gives
$\Lambda_t(\widehat\eta_t,\widehat\ell_t)\geq0$.
Combining \eqref{eq:scorerate}--\eqref{eq:scalelower} with \eqref{eq:nuisancecontrast} gives
\begin{equation}\label{eq:mletradeoff}
 \widehat u_t^2E_t\bigl[\rho(\widehat\eta_t)-W_t/E_t\bigr]
 \leq O_{\mathrm{a.s.}}\!\left(1+|\widehat u_t|
              \sqrt{(1+n_t)\log\log(e^e+n_t)}\right)
       +o_{\mathrm{a.s.}}(1)\widehat u_t^2W_t.
\end{equation}
Choose a sufficiently large deterministic logarithmic exploration coefficient. The uniform oracle confidence bound in Appendix~\ref{app:directions} and posterior variance comparability then imply the following eventually for all $x$:
\[
 a_{t+1}(x)\geq f(x)+
       \bigl[b\sqrt{\log(e+t)}-\Delta_t\bigr]\sigma_{*,t}(x)
\]
for some deterministic $b>0$. If $o_{t+1}>0$, evaluation at a maximizer of $f$ implies $\Delta_t>b\sqrt{\log(e+t)}$. Theorem~\ref{thm:directions} and $\zeta_t\to0$ therefore give \eqref{eq:badenergy}. In particular,
$\widehat u_t^2n_t\geq c\log(e+t)$
on all sufficiently late such rounds, by \eqref{eq:scorerate}.

Divide \eqref{eq:mletradeoff} by $\widehat u_t^2E_t$. We have $E_t\geq n_t/2$ and $n_t\leq t$. Together with the preceding lower bound these imply that the first remainder is at most a pathwise constant times
\[
 \frac{1}{\log(e+t)}+
 \sqrt{\frac{\log\log(e^e+t)}{\log(e+t)}},
\]
which vanishes. The other remainder vanishes because $W_t/E_t$ is bounded. Thus
$\rho(\widehat\eta_t)-W_t/E_t\leq o(1)$ along the rounds under consideration. Substituting
$W_t/E_t+\mathcal I_t/E_t\to1$ from Theorem~\ref{thm:feedback} proves \eqref{eq:badinformation}.

Each sufficient information condition stated after Theorem~\ref{thm:mleoptimism} excludes an infinite subsequence of positive acquisition shortfalls. Hence $o_t=0$ eventually almost surely and $\mathcal O_T$ is eventually constant. The conditional regret conclusion then follows from Theorem~\ref{thm:localized}.

\section{Separation of objective learning and covariance information}\label{app:imbalance}
For every noninteger $\nu>0$ we construct a deterministic sampling sequence with uniform reduction of posterior uncertainty for which
\[
 q_{T_j}/n_{T_j}\to0,
 \qquad \mathcal I_{T_j}/n_{T_j}\to0
 \quad\text{almost surely}
\]
along a deterministic subsequence. Theorem~\ref{thm:feedback} then gives $W_{T_j}/n_{T_j}\to1$. The idea is to create many kernel-matrix eigenvalues small relative to the noise. Their contributions to $n_t$ can add up even when their squared contributions to $q_t$ are summable. We first achieve this with replicated evaluations on a line and then add a sufficiently sparse dense sequence to reduce uncertainty throughout $\X$. This is not a GP-UCB trajectory or a regret lower bound.

\subsection{Construction of the evaluation locations}
Take points $x_j=2^{-j}$ on a coordinate line and
$m_j=\left\lceil2^{2\nu j}j^{-b}\right\rceil$, $\tfrac12<b<1,$
replications at $x_j$. The restriction of the Mat\'ern process to this line has the one-dimensional Mat\'ern covariance of the same smoothness. Let $k=\lfloor\nu\rfloor$. The derivatives at zero through order $k$ exist in mean square. Conditioning on these derivatives splits the covariance into a positive-semidefinite component of rank at most $k+1$ and a conditional residual covariance.

The residual variance at $x$ is at least $cx^{2\nu}$. Choose a smooth RKHS bump centered at $x$ with radius proportional to $x$ and support away from zero. Set its value at the center to one. Its derivatives at zero vanish. The spectral characterization of the one-dimensional Mat\'ern RKHS \citep[Example~2.8]{kanagawa2018} gives squared norm at most $Cx^{-2\nu}$: rescaling a fixed smooth bump by $x$ multiplies its Fourier transform by $x$ and rescales frequency by $x$. The norm bound follows by integrating against $(1+|\omega|^2)^{\nu+1/2}$. The conditional variance formula gives the lower bound.

For an upper bound on residual correlations, consider the Taylor remainder
\[
 R(x)=f(x)-\sum_{l=0}^k\frac{x^l}{l!}f^{(l)}(0),
 \qquad
 r_k(v)=e^{iv}-\sum_{l=0}^k\frac{(iv)^l}{l!}.
\]
The conditional residual covariance is dominated in positive-semidefinite order by the covariance of $R$: the conditional projection minimizes the variance of every linear combination, whereas the Taylor polynomial is one possible linear prediction from the derivatives.

For $0<\delta<\min(\nu-k,k+1-\nu)$, the bound
$|r_k(v)|\leq C\min(|v|^{k+1},|v|^k)$ gives, for $0<x\leq y\leq1$,
\[
 |\operatorname{Cov}(R(x),R(y))|
 \leq Cx^{\nu+\delta}y^{\nu-\delta}.
\]
Indeed, split the spectral integral at $1/y$ and $1/x$. The first and third regions contribute at most
$Cx^{k+1}y^{2\nu-k-1}$ and $Cx^{2\nu-k}y^k$, respectively. The middle contribution is bounded by their sum, with an additional logarithm when $2k+1=2\nu$. The strict choice of $\delta$ absorbs that logarithm and proves the displayed bound.

\subsection{Replication counts and spectral bounds}
After averaging the $m_j$ observations at each point and multiplying the average by $\sqrt{m_j}$, the noise variance is again $\lambda$. For the first $J$ distinct points, the resulting signal covariance matrix is
$K_J^{\mathrm{agg}}=D_JK_JD_J$, $D_J=\operatorname{diag}(\sqrt{m_1},\ldots,\sqrt{m_J}).$
Its eigenvalues are precisely the nonzero eigenvalues of the full replicated-design Gram matrix. Thus it gives the same quantities $n_t$ and $q_t$.

The weighted Taylor-remainder covariance has entries bounded by
$C(ij)^{-b/2}2^{-\delta|i-j|}$. Their squared sum is finite because $2b>1$ and the off-diagonal decay is geometric. Let $B_J$ be the weighted conditional residual covariance. Positive-semidefinite domination therefore gives
\[
 \sup_J\norm{B_J}_{\mathrm{HS}}<\infty,
 \qquad
 \tr B_J\geq c\sum_{j\leq J}j^{-b}\longrightarrow\infty.
\]
The aggregate covariance $K_J^{\mathrm{agg}}$ is $B_J$ plus a positive-semidefinite matrix of rank at most $k+1$. Eigenvalue monotonicity and
\[
 \tr\bigl[B_J(B_J+\lambda I)^{-1}\bigr]
 \geq\frac{\tr B_J}{\lambda+\norm{B_J}_{\mathrm{op}}}
\]
show that $n_t$ diverges along this sequence. In contrast, eigenvalue interlacing gives
\[
 q_t\leq k+1+\lambda^{-2}\norm{B_J}_{\mathrm{HS}}^2,
\]
so $q_t$ remains bounded. The sequence therefore produces increasingly many small reductions in posterior uncertainty, without a comparable increase in scale information.

\subsection{Uniform uncertainty reduction}
Interleave the preceding sequence with a deterministic exploration sequence that repeats every point of a countable dense subset of $\X$ infinitely often. At stage $j$ add exploration observations, with $L_j$ denoting their cumulative number, and extend the replicated sequence until
$n_{T_j}\geq2^{2j}(L_j+C).$
This is possible because its effective dimension diverges. Cauchy interlacing between the full Gram matrix and the principal submatrix of irregular observations gives $q_{T_j}\leq L_j+C$. Consequently,
$\frac{q_{T_j}}{n_{T_j}}\leq2^{-2j}.$
For deterministic sampling locations, the Gaussian score identity is
$\E_*\mathcal I_{T_j}=q_{T_j}/2$. Hence
\[
 \Pstar\!\left(\frac{\mathcal I_{T_j}}{n_{T_j}}>2^{-j}\right)
 \leq2^{-j-1},
\]
and Borel--Cantelli proves $\mathcal I_{T_j}/n_{T_j}\to0$ almost surely.

Repeated observations make the posterior variance vanish at each point of the dense subset. Uniform equicontinuity of the posterior standard deviations then gives uniform convergence to zero on $\X$. The construction works in every finite dimension: use the coordinate line for the irregular observations and the whole domain for the dense exploration sequence.

\section{Predictive divergence under a fixed covariance-scale error}\label{app:lower}
The sequential prediction bound in Theorem~\ref{thm:prediction} concerns the changing MLE. To illustrate why fitting matters for prediction, we contrast it with a fixed incorrect covariance scale. The construction below concerns deterministic observation locations and predictive divergence, rather than a GP-UCB trajectory or an optimization lower bound.

\begin{proposition}\label{prop:lower}
Fix $\eta>0$ with $\eta\ne1$, and consider the candidate GP with covariance $\eta k_*$ and the same noise variance $\lambda$. Let $D_t(\eta)$ be the conditional predictive KL divergence from the true model to this fixed candidate. For every sufficiently large $T$, there is a deterministic sequence of $T$ observation locations such that
\[
 \E_*\sum_{t\leq T}D_t(\eta)
 \geq c_\eta T^{d/(2\nu+d)},
\]
where $c_\eta>0$ is independent of $T$.
\end{proposition}

\subsection{Likelihood bounds under adaptive sampling}
We first give an identity that is valid even under adaptive sampling, provided the same observation policy is used under both models. Let $\mathbb P_\theta^{(T)}$ and $\mathbb P_*^{(T)}$ denote the laws of the observation history through time $T$, including the common independent algorithmic randomization. These are finite-history laws, not the laws of the entire latent GP. With
$E=B_\theta-I$, $Q=\Phi_TA_{*,T}^{-1/2}$, $z=A_{*,T}^{-1/2}Y_T$, $S=Q^*EQ,$
the matrix likelihood and the sequential likelihood factorization give
\[
 2\log\frac{d\mathbb P_*^{(T)}}{d\mathbb P_\theta^{(T)}}
 =\log\det(I+S)-z^\top S(I+S)^{-1}z.
\]
Write its right-hand side as
\[
 \bigl[\log\det(I+S)-\tr S\bigr]
 +\bigl[\tr S-z^\top Sz\bigr]
 +z^\top S^2(I+S)^{-1}z.
\]
The first bracket is nonpositive. The second has zero expectation by \eqref{eq:trace} because $Qz=\mu_{*,T}$ and $QQ^*=I-P_{*,T}$ while $E$ is fixed. Finally, $I+S\succeq m_0I$ and $\norm Q\leq1$ imply
\[
 z^\top S^2(I+S)^{-1}z
 \leq m_0^{-1}\norm{E\mu_{*,T}}^2.
\]
Take expectations and use the likelihood chain rule. Applying \eqref{eq:trace} to $E^2$ then gives
\[
 \E_*\sum_{t\leq T}D_t(\theta)
 \leq\frac{1}{2m_0}
 \E_*\tr\bigl[(B_\theta-I)^2(I-P_{*,T})\bigr].
\]

\subsection{Lower bound for a replicated grid}
To prove Proposition~\ref{prop:lower}, take the $M=L^d$ lattice points
$x_j=h j$, $j\in\{0,\ldots,L-1\}^d$, $h=L^{-1},$
and let $K_M$ be their true Gram matrix. The Mat\'ern spectral density is bounded below by $ch^{2\nu+d}$ on $[-\pi/h,\pi/h]^d$. For every $u\in\mathbb R^M$ spectral representation and the orthogonality of the lattice exponentials therefore give
\begin{align*}
 u^\top K_Mu
 &\geq ch^{2\nu+d}
   \int_{[-\pi/h,\pi/h]^d}
   \left|\sum_j u_j e^{i\omega^\top x_j}\right|^2\,d\omega\\
 &\geq ch^{2\nu}\norm u^2.
\end{align*}
Repeat each lattice point $m=\lceil h^{-2\nu}\rceil$ times. At budget $N=Mm$ the covariance matrix has exactly $M$ positive eigenvalues $\kappa_j$. Each equals $m$ times an eigenvalue of $K_M$ and is therefore bounded below by a fixed positive constant.

For this deterministic design the observation vectors are multivariate Gaussian under both models. If $p_j=\kappa_j/(\kappa_j+\lambda)$, their joint KL divergence is
\[
 \frac12\sum_{j=1}^{M}
 \left[
 \log\bigl(1+(\eta-1)p_j\bigr)
 +\frac{1}{1+(\eta-1)p_j}-1
 \right].
\]
The lower bound on $\kappa_j$ implies $p_j\in[p_0,1]$ for a fixed $p_0>0$. For fixed $\eta\ne1$, the summand is continuous and strictly positive on this interval. The joint KL divergence is therefore at least $c_\eta M$. By the sequential likelihood chain rule it equals $\E_*\sum_{t\leq N}D_t(\eta)$.

The lattice budgets satisfy $N=L^d\lceil L^{2\nu}\rceil\asymp L^{d+2\nu}$. For an arbitrary sufficiently large $T$, take the largest such budget not exceeding $T$ and append arbitrary deterministic evaluations. Consecutive lattice budgets have bounded ratio, so the chosen $M$ is at least $cT^{d/(2\nu+d)}$. Nonnegativity of the additional predictive KL divergences proves the proposition.

\end{document}